\documentclass{article}

\usepackage{amsmath}
\usepackage[utf8]{inputenc} 
\usepackage[T1]{fontenc}    
\usepackage{hyperref}       
\usepackage{url}            
\usepackage{booktabs}       
\usepackage{amsfonts}       
\usepackage{nicefrac}       
\usepackage{microtype}      
\usepackage{xcolor}         
\usepackage{booktabs}
\usepackage{multirow}
\usepackage{graphicx}
\usepackage{pdflscape}
\usepackage{subcaption}
\usepackage{booktabs}
\usepackage{multirow}
\usepackage{bm}
\usepackage{wrapfig}
\usepackage{bm}
\usepackage{float}
\usepackage{tabularx}
\usepackage{array}
\usepackage{xcolor}
\title{Control First, Robustness Next: Decoupled Representation Learning for Visual RL Generalization}

\usepackage[main, final]{neurips_2026}

\title{
Control First, Robustness Next:
Decoupled Representation Learning for Visual RL Generalization
}

\author{
Chanyong Heo$^{1}$ \quad
Hyelyn Jeong$^{1}$ \quad
Jongchan Park$^{1}$ \quad
Seungjun Oh$^{1}$ \quad
Yusung Kim$^{1,2}$
}

\begin{document}
\maketitle

\begingroup
\renewcommand{\thefootnote}{}

\makeatletter
\renewcommand{\@makefntext}[1]{\noindent #1}
\makeatother

\footnotetext{
$^{1}$Department of Artificial Intelligence,
Sungkyunkwan University, Republic of Korea.\\
$^{2}$PLAIF, Republic of Korea.\\
\hspace*{0.5em}Correspondence to: Yusung Kim
(\texttt{yskim525@skku.edu}).
}
\endgroup

\begin{abstract}
Visual reinforcement learning (RL) is promising for real-world problems such as autonomous driving, robotic locomotion, and manipulation, but remains highly vulnerable to visual distribution shifts between training and deployment. Existing methods improve robustness through Q-consistency regularization, masking, and auxiliary objectives, yet most of them follow a coupled representation learning paradigm in which control-oriented and robustness-oriented representation learning are jointly optimized within the same training framework. We argue that this coupled structure can introduce harmful interference between
control learning and robustness learning, degrading original-environment control performance and limiting generalization under visual shifts. To address this issue, we propose \textbf{Separate Then Align Representations (STAR)}, which reformulates visual RL generalization as a problem of decoupled representation learning. Specifically, we first learn a control-relevant reference representation through online RL under weak augmentation, and then perform an offline post-representation alignment stage that maps strongly augmented inputs back to this reference representation. Experiments on RL-ViGen benchmarks spanning DMControl and Robosuite show that \textbf{STAR} achieves strong generalization under visual distribution shifts while better preserving performance in the original environment than prior coupled approaches. Our project page is available at \href{https://mark-98.github.io/star-project-page/}{https://mark-98.github.io/star-project-page/}
\end{abstract}

\newcommand{\method}{\textsc{YourMethod}}

\section{Introduction}
Visual reinforcement learning (visual RL) has emerged as a promising approach for learning control policies directly from image observations, with applications in autonomous driving, robotic locomotion, and manipulation~\citep{levine2016end}. However, visual RL policies often suffer from severe performance degradation when the visual distribution changes between training and evaluation, such as changes in background, lighting, object materials, or textures~\citep{Song2020Observational,soda}. Since such visual variations commonly occur in real-world environments even when the underlying task remains unchanged, robust generalization under visual distribution shift is essential for the practical deployment of visual RL.

To improve visual robustness, prior work has explored data augmentation, Q-consistency regularization, saliency- or masking-based methods, and various auxiliary objectives~\citep{laskin2020reinforcement,drq,soda,svea,sgqn,sam-g}. Although these methods differ in their specific designs, they commonly optimize robustness-oriented signals together with policy and value learning within the same online training process~\citep{smg,simgrl,pqda}. We refer to this as a coupled representation learning paradigm, where control-oriented representation learning and robustness-oriented representation learning are co-optimized and directly shape the same learned representation. Even when weakly augmented observations are used for the RL objective and strongly augmented observations are used for consistency or auxiliary objectives, the resulting representation is still influenced by both control and robustness signals during policy optimization.

We argue that this coupling is a central bottleneck in robust visual RL. Strong perturbations and robustness objectives introduced during policy optimization may suppress not only nuisance visual variations but also task-relevant cues required for accurate policy and value estimation. As a result, objectives intended to improve visual robustness can interfere with the formation of control-relevant representations, destabilizing RL training and degrading performance even in the original environment. This issue is particularly critical in manipulation tasks, where subtle geometric structures, object relations, and contact-relevant visual cues can significantly affect action values~\citep{levine2016end,jangir2022look}. Thus, the key challenge is not merely to design stronger augmentations or additional auxiliary losses, but to determine how control learning and robustness learning should be structured.

While most prior methods optimize control learning and robustness learning jointly, related work such as SECANT~\citep{secant} has explored staged robustification after initial policy learning. However, it improves robustness through additional online policy-distillation training. In contrast, we aim to robustify a trained control policy purely at the representation level, without additional environment interaction or actor-critic retraining.

To this end, we propose \textbf{Separate Then Align Representations (STAR)}, a
decoupled representation learning framework for visual RL generalization. STAR
first learns a control-relevant representation through standard online RL under
weak augmentation, without applying strong perturbation-based robustness
objectives during policy optimization. It then freezes the learned control
encoder as a fixed reference and trains a robust encoder offline to map strongly
augmented observations back to this reference representation space. In this way,
STAR turns robustification from a moving-target alignment problem during online
RL into a fixed-target representation recovery problem after control learning. Because the robustness objective is defined over latent representations rather
than policy-specific action outputs, STAR can serve as a modular post-hoc
robustification method for pretrained image-based control models, including
visual RL agents and imitation-based visuomotor policies such as Diffusion
Policy.



We evaluate the proposed framework on DMControl and Robosuite environments in the RL-ViGen benchmark~\citep{rl-vigen}. Our results show that the proposed decoupled framework better preserves original-environment performance while improving robustness under visual distribution shifts. We further demonstrate that the same representation-level alignment principle can improve the visual robustness of diffusion policies trained from limited demonstration data.

Our contributions are summarized as follows:

\begin{itemize}

\item We empirically demonstrate that coupling robustness representation learning with online control learning is associated with increased representation drift and TD residuals, indicating instability in both representations and critic learning.

\item We propose STAR, a decoupled visual RL framework that separates control learning from robustness learning by performing offline alignment of strongly perturbed observations to a fixed control-relevant reference representation learned through online RL.

\item We demonstrate across DMControl and Robosuite that STAR improves visual generalization while better preserving original-environment performance, and further validate its extensibility to pretrained imitation-based visuomotor policies such as Diffusion Policy.

\end{itemize}

\section{Background}

\subsection{Visual reinforcement learning}
We consider a control problem defined by an underlying Markov decision process~\citep{mdp}
$\mathcal{M}=(\mathcal{S},\mathcal{A},P,r,\gamma)$, where $\mathcal{S}$ is the state
space, $\mathcal{A}$ is the action space, $P(s_{t+1}\mid s_t,a_t)$ is the transition
probability, $r(s_t,a_t)$ is the reward function, and $\gamma\in[0,1)$ is the
discount factor. The goal is to learn a policy $\pi$ that maximizes the expected
discounted return $J(\pi)=\mathbb{E}_{\pi}[\sum_{t=0}^{T}\gamma^t r(s_t,a_t)]$.

In visual reinforcement learning, the agent does not observe the underlying state $s_t$ directly. Instead, it receives an image observation, where the same control state may appear differently due to background, lighting, texture, or camera noise. In this work, we consider the setting where policy performance degrades under visual distribution shifts even though the underlying control dynamics remain nearly unchanged. This happens because visually different observations of the same control state can be encoded into inconsistent representations. Our goal is therefore to learn control-consistent representations that remain stable under such visual changes.

\subsection{Soft actor-critic training}

Our visual RL backbone follows the DrQ training scheme, which is based on Soft Actor-Critic (SAC) with weak image augmentation~\citep{drq,sac}. Given a latent representation $z_t = E(o_t)$, the critic is trained using the soft Bellman target
\begin{equation}
\label{eq:target q}
y_t
=
r_t
+
\gamma
\left(
Q_{\bar{\theta}}(z_{t+1}, a_{t+1})
-
\alpha \log \pi_\phi(a_{t+1}\mid z_{t+1})
\right),
\qquad
a_{t+1}\sim \pi_\phi(\cdot\mid z_{t+1}),
\end{equation}
and the critic loss is
\begin{equation}
\mathcal{L}_{\mathrm{critic}}
=
\mathbb{E}_{(o_t,a_t,r_t,o_{t+1})\sim\mathcal{B}}
\left[
\left(
Q_{\theta}(z_t,a_t)-y_t
\right)^2
\right].
\end{equation}

The actor is trained with the entropy-regularized objective
\begin{equation}
\mathcal{L}_{\mathrm{actor}}
=
\mathbb{E}_{o_t\sim\mathcal{B},\, a_t\sim\pi_\phi(\cdot\mid z_t)}
\left[
\alpha \log \pi_\phi(a_t\mid z_t)
-
Q_{\theta}(z_t,a_t)
\right].
\end{equation}

\subsection{Weak and strong visual augmentations}
\label{subsec:augmentations}

We use two types of visual augmentations. A \emph{weak augmentation}
$f_{\mathrm{weak}}$ denotes random shift, a standard augmentation in visual RL
that preserves most task-relevant visual content~\citep{drq}. A \emph{strong
augmentation} $f_{\mathrm{strong}}$ denotes random overlay, which blends the
observation with an external image~\citep{Places} and introduces larger appearance changes in
background, texture, and color~\citep{soda}. Specifically, given an observation
$o$ and an external overlay image $b$, random overlay constructs
\begin{equation}
    \tilde{o}
    =
    (1-\alpha)o + \alpha b,
    \qquad
    \alpha \sim \mathrm{Uniform}(0,1).
    \label{eq:random_overlay}
\end{equation}
In our framework, $f_{\mathrm{weak}}$ is used during online control learning,
while $f_{\mathrm{strong}}$ is used to construct perturbed observations for
post-representation alignment.

\section{Motivation}
\label{sec:motivation}

Many visual RL generalization methods jointly optimize control
learning and robustness-oriented representation learning.
However, learning control-relevant features and invariance
to visual perturbations simultaneously can introduce interference,
as both objectives influence the same representation.
In actor-critic RL, the representation evolves through
bootstrapped critic updates while robustness objectives
encourage invariance through regularization or auxiliary
losses~\citep{svea,sgqn,smg,simgrl,pqda}.
Following standard practice, the visual encoder is updated
primarily through the critic loss~\citep{drq,svea}.

\begin{figure}[h]
    \centering
    \scriptsize
    \setlength{\tabcolsep}{1.5pt}

    \begin{tabular}{@{}c c c@{}}
        \textbf{Return} &
        \textbf{Rep. Drift} &
        \textbf{Norm. TD Error}
        \\[-0.5mm]

        \cmidrule(lr){1-1}
        \cmidrule(lr){2-2}
        \cmidrule(lr){3-3}

        \includegraphics[width=0.31\columnwidth]{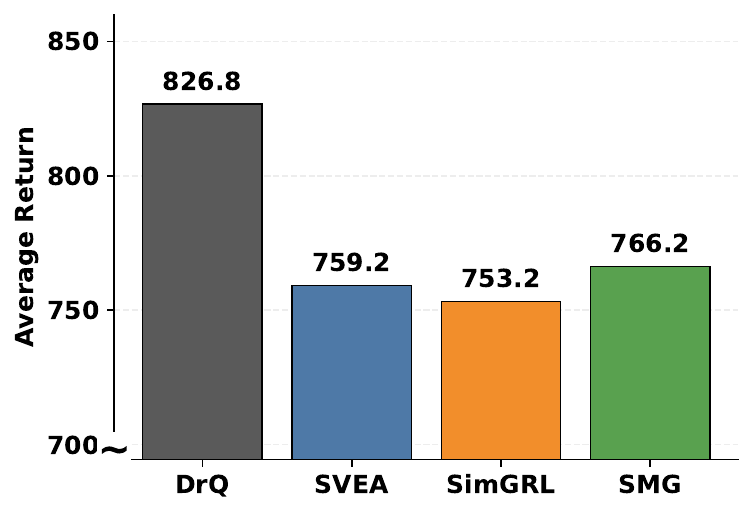}
        &
        \includegraphics[width=0.31\columnwidth]{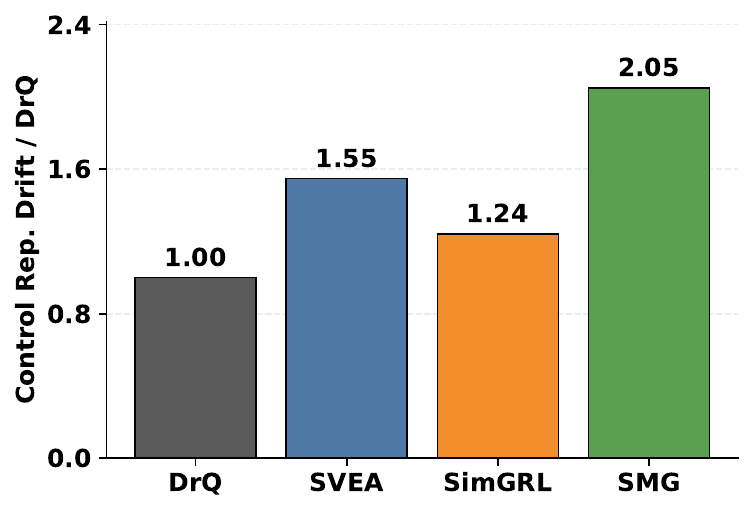}
        &
        \includegraphics[width=0.31\columnwidth]{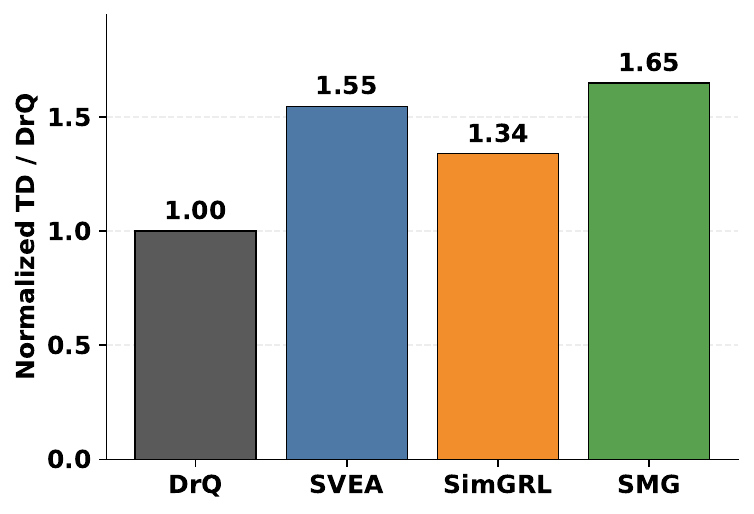}
        \\[-0.5mm]

        \multicolumn{3}{c}{\textbf{(a) DMC}}
        \\[1.5mm]

        \includegraphics[width=0.31\columnwidth]{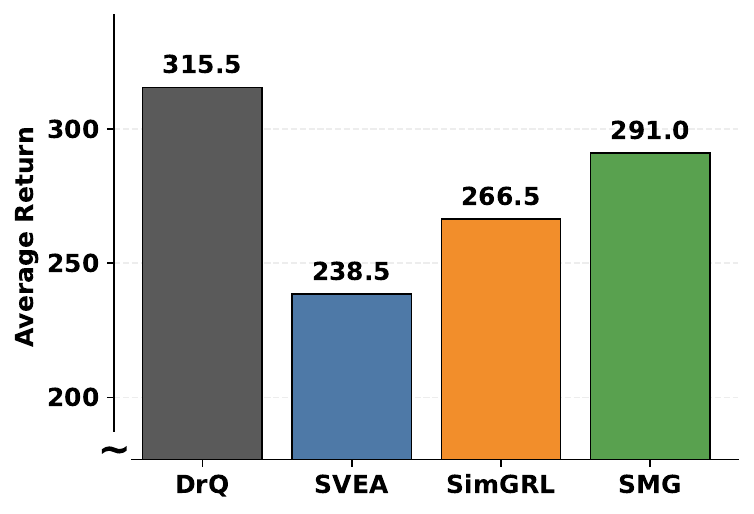}
        &
        \includegraphics[width=0.31\columnwidth]{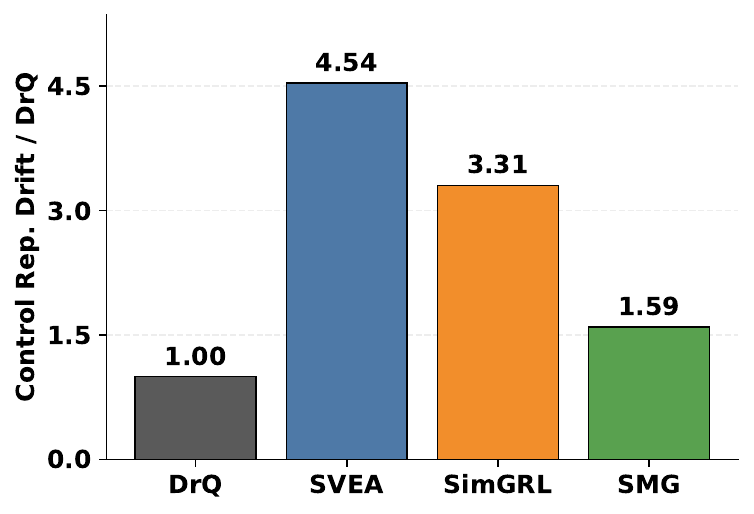}
        &
        \includegraphics[width=0.31\columnwidth]{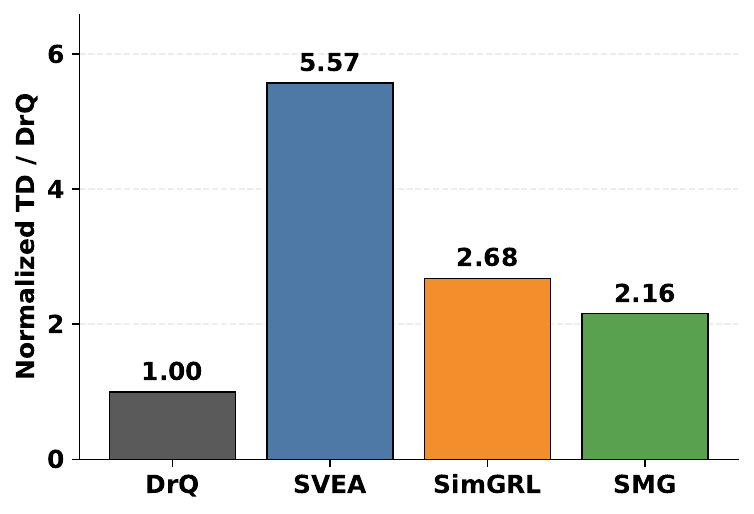}
        \\[-0.5mm]

        \multicolumn{3}{c}{\textbf{(b) Robosuite}}
    \end{tabular}

    \caption{
    From left to right: in-distribution return, representation drift,
    and normalized TD error.
    The latter two are normalized by DrQ ($=1.0$) within each task
    and averaged across tasks.
    See Appendix~\ref{app:diagnostic_metrics} for details.
    }
    \label{fig:motivation}
\end{figure}

\paragraph{Representation and TD-learning changes under coupled learning.}
Figure~\ref{fig:motivation} compares source-domain performance
and learning diagnostics.
Representation drift measures the cosine distance between
critic-input representations of fixed observations at
50K-step intervals, capturing differences between training stages.
Normalized TD error measures the mean absolute Bellman residual
relative to the target magnitude.
Details are provided in Appendix~\ref{app:diagnostic_metrics}.

DrQ~\citep{drq} achieves higher average source-domain return
than SVEA~\citep{svea}, SMG~\citep{smg}, and
SimGRL~\citep{simgrl} on both DMC and Robosuite.
In the reported aggregates, coupled methods also exhibit
larger representation drift and normalized TD error.
These reach $1.24$--$2.05\times$ and $1.34$--$1.65\times$
the DrQ levels on DMC, and up to $4.54\times$ and
$5.57\times$ on Robosuite, respectively.
Thus, the observed differences are reflected not only
in source-domain performance but also in representation
evolution and critic residuals.

A key difficulty is that robustness is optimized while
the control representation is still evolving through
online RL.
Representations induced by strongly augmented observations
must therefore adapt both to visual perturbations and
to a changing control representation.
This motivates a simple principle:
\emph{control first, robustness next}.
STAR first establishes the representation needed for
control and then learns robustness relative to
this fixed representation.

\section{Method}
\label{sec:method}

STAR consists of two stages.
Let $E_C$ denote the encoder that produces the latent representation used
for control.
In Stage 1, $E_C$ is trained through DrQ-style online RL with an auxiliary
forward-dynamics objective to learn a control-relevant reference
representation.

After Stage 1, the reference encoder and downstream controller are frozen.
In Stage 2, a robust encoder $E_R$, initialized from $E_C$, and an alignment
module $g_\phi$ are trained offline to recover the fixed reference
representation from strongly augmented observations.
Only the robust visual pathway is updated during this stage.

We refer to this Stage-2 procedure as
\emph{Post-Representation Alignment} (PRA), while STAR denotes the complete
two-stage framework.

\subsection{Stage 1: control-oriented reference learning}
\label{sec:reference_latent_learning}

In Stage 1, we train a visual RL agent in the source environment following the DrQ-style~\citep{drq} training pipeline. We do not apply strong perturbation-based robustness objectives during this stage.
The purpose of Stage 1 is to learn a stable control representation that can later serve as the reference for post-representation alignment.

Let \(E_C\) denote the encoder, including the visual encoder and projection module.
Given an observation \(o_t\), the encoder produces a latent representation\[
    z_t^C = E_C(o_t),
\]
which is used by both the actor and critic for policy and value learning.

In addition to the standard actor-critic losses, we add a lightweight forward dynamics objective to encourage the latent representation to capture action-conditioned transition information  given a transition \((o_t, a_t, o_{t+1})\), the dynamics model predicts the next latent representation:
\begin{equation}
    \mathcal{L}_{\mathrm{FDM}}
    =
    \mathbb{E}_{\mathcal{B}}
    \left[
    \left\|
    F_{\psi}(z_t^C, a_t)
    -
    \mathrm{sg}[z_{t+1}^C]
    \right\|_2^2
    \right],
    \label{eq:dynamics_loss}
\end{equation}
where \(z_{t+1}^C = E_C(o_{t+1})\) and \(\mathrm{sg}[\cdot]\) denotes stop-gradient.

The Stage 1 representation objective is Eq \ref{eq:stage1_loss} .
\begin{equation}
    \mathcal{L}_{\mathrm{ctrl\text{-}rep}}
    =
    \mathcal{L}_{\mathrm{critic}}
    +
    \lambda \mathcal{L}_{\mathrm{FDM}}.
    \label{eq:stage1_loss}
\end{equation}
After Stage 1, \(E_C\) is frozen, and its output \(z_t^C\) is used as the target reference latent.   

\begin{figure*}[t]
    \centering
    \includegraphics[width=0.95\textwidth]{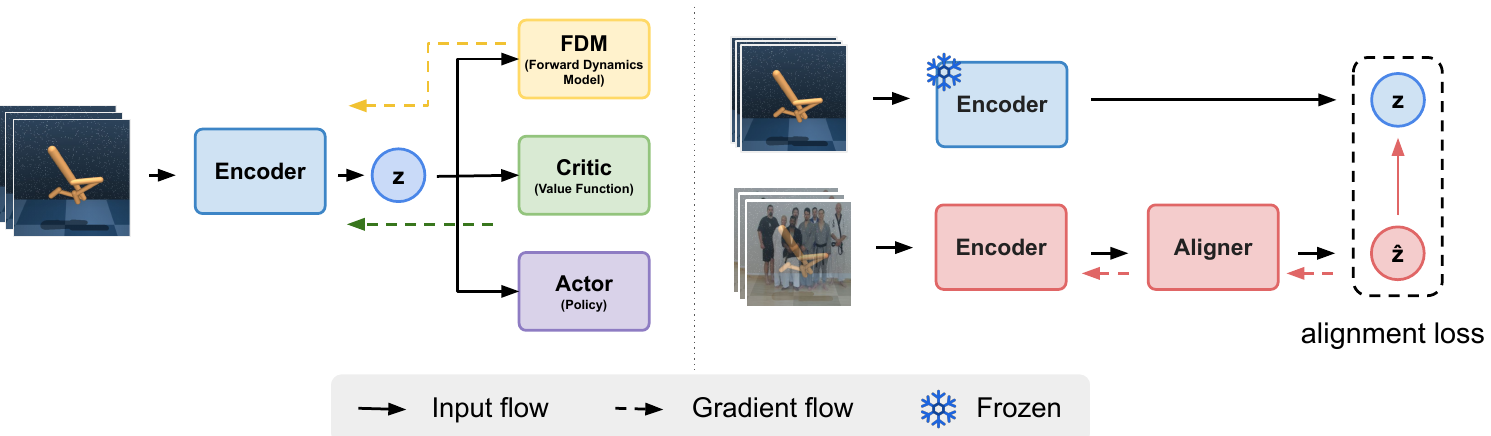}

    \begin{minipage}{0.45\textwidth}
        \centering
        \small
        (a) Stage 1: online control-oriented learning.
    \end{minipage}
    \hfill
    \begin{minipage}{0.45\textwidth}
        \centering
        \small
        (b) Stage 2: offline post-representation alignment.
    \end{minipage}

\caption{
Overview of the proposed two-stage framework.
Stage 1 learns the reference latent \(z\) using forward dynamics and critic objectives to capture transition- and value-relevant information.
Stage 2 freezes the pretrained actor and critic and aligns the shifted latent \(\hat{z}\) with \(z\).
}
    \label{fig:method_overview}
\end{figure*}

\subsection{Stage 2: offline post-representation alignment}
\label{sec:posthoc_alignment}

After online RL-based control learning, we perform robustification without any
additional environment interaction. We use only observations from the replay
buffer $\mathcal{D}$ collected during Stage 1. The control encoder $E_C$ is
frozen and serves as the reference encoder, while a robust encoder $E_R$ is
initialized from $E_C$ and updated during alignment.

For each observation $o_t \sim \mathcal{D}$, we construct a weakly augmented
view $o_t^{\mathrm{w}} = f_{\mathrm{weak}}(o_t)$ and a strongly perturbed view
$\tilde{o}_t = f_{\mathrm{strong}}(o_t)$.
The weak augmentation uses the same random shift as in Stage 1, while
the strong augmentation introduces diverse visual perturbations.
We obtain a reference representation from the weak view using the
frozen control encoder $E_C$, and an aligned robust representation
from the strongly perturbed view using $E_R$ and $g_\phi$:
\begin{equation}
    z_t^{\mathrm{ref}}
    =
    \mathrm{sg}\!\left[
    E_C(o_t^{\mathrm{w}})
    \right], \quad
    z_t^R
    =
    g_\phi\!\left(E_R(\tilde{o}_t)\right),
\end{equation}
where $\mathrm{sg}[\cdot]$ denotes stop-gradient and $g_\phi$ is a
lightweight alignment module.
We train $E_R$ and $g_\phi$ to align the robust representation
with the fixed control-relevant reference by minimizing
\begin{equation}
    \mathcal{L}_{\mathrm{align}}
    =
    \mathbb{E}_{o_t \sim \mathcal{D}}
    \left[
    \left\|
    z_t^R - z_t^{\mathrm{ref}}
    \right\|_2^2
    \right].
\end{equation}

For the strong augmentation $f_{\mathrm{strong}}$, we use the random overlay
defined in Eq.~\eqref{eq:random_overlay}. Since the mixing coefficient
$\alpha$ is sampled for each observation; the robust encoder is exposed to a range of perturbation strengths, from mild appearance changes to severe visual corruptions. This avoids relying on a single fixed overlay ratio and encourages the robust encoder to align perturbed observations of varying difficulty to the same reference latent.

During Stage 2, only the robust encoder $E_R$ and the alignment module
$g_\phi$ are updated. The reference encoder $E_C$, actor, critic, and optional
forward dynamics module remain fixed. Thus, robustification is performed purely at the representation level: strongly perturbed observations are mapped back to the fixed control-relevant latent learned during Stage 1, without policy or critic retraining.

\subsection{Inference with the Fixed Controller}
\label{sec:inference}

As illustrated in Figure~\ref{fig:method_overview}(b), Stage 2 trains the
robust encoder $E_R$ and alignment module $g_\phi$ to recover the latent
representation produced by the Stage-1 reference encoder $E_C$ from
strongly augmented observations.
At evaluation time, the robust pathway $g_\phi \circ E_R$ replaces $E_C$,
while the learned controller remains fixed.

At inference, an observation $o_t$ is mapped by the robust pathway to the
aligned representation $z_t^R = g_\phi(E_R(o_t))$, which is passed directly
to the frozen controller.
The reference encoder $E_C$ is used only to construct alignment targets
during Stage 2 and is not required at inference.

\section{Experiments}

We evaluate the proposed \emph{decoupled representation learning} framework from four complementary perspectives. Specifically, our experiments are designed to answer the following questions.

\begin{list}{}{\setlength{\leftmargin}{1.2em}
               \setlength{\itemsep}{0.35em}
               \setlength{\topsep}{0.4em}}
    \item \textbf{Q1. Effectiveness of decoupled representation learning.}
    Can the proposed decoupled representation learning framework improve visual robustness under distribution shifts while preserving performance in the original environment?

    \item \textbf{Q2. Performance on contact-rich manipulation.}
    Does the proposed method achieve stronger performance than prior robust visual RL baselines on contact-rich manipulation tasks?

    \item \textbf{Q3. Roles of Dynamics Supervision and Stage-2 Alignment.}
    What are the respective contributions of Stage-1 dynamics supervision
    and Stage-2 post-representation alignment?

    \item \textbf{Q4. Policy-class extensibility.}
    Can the proposed method be applied not only to pretrained visual RL policies but also to other policy classes, including imitation-based policies such as Diffusion Policy?
\end{list}

Together, these questions allow us to assess whether the proposed decoupled representation learning framework can effectively improve visual robustness, remain competitive on contact-rich manipulation tasks, and extend to diverse policy classes.

\subsection{Experimental setup}

\subsubsection{Baselines}
\label{sec:baselines}

We compare \textbf{STAR} with representative robust visual RL baselines. 
\textbf{DrQ}~\citep{drq} is the vanilla baseline, using random shift without an explicit robustness objective. \textbf{SVEA}~\citep{svea}, \textbf{SGQN}~\citep{sgqn}, \textbf{SMG}~\citep{smg}, and \textbf{SimGRL}~\citep{simgrl} introduce robustness-oriented objectives during online RL, such as value consistency, saliency guidance, reconstruction or feature consistency, and strong visual augmentation. We also compare with \textbf{SECANT}~\citep{secant}, a staged robustification baseline that first trains a teacher policy and then learns a robust student policy in a second stage.

\subsubsection{Benchmarks and metrics}

We evaluate \textbf{STAR} on the RL-ViGen benchmark~\citep{rl-vigen}, which tests visual generalization under distribution shifts such as changes in background, color, texture, lighting, and object appearance. We consider two environment groups: DMC-GB, based on the DeepMind Control Suite~\citep{DMC}, and Robosuite manipulation tasks~\citep{robosuite}.

For online RL experiments, we evaluate on DMC-GB tasks including
\textit{walker walk}, \textit{cheetah run}, \textit{finger spin}, and
\textit{cartpole swingup}, as well as Robosuite tasks including \textit{Door}
and \textit{TwoArmPegInHole}. These policies are trained in the original
environment and evaluated zero-shot under visual distribution shifts. We report
episodic return as the evaluation metric.

To evaluate the extensibility of representation-level alignment beyond online
RL policies, we also consider pretrained imitation-based visuomotor policies.
Specifically, we train Diffusion Policy models~\citep{diffusion-policy} from
expert demonstrations on two Robosuite tasks, \textit{PickPlaceCan} and
\textit{NutAssemblySquare}, and apply our offline alignment objective to their
visual representations. For these diffusion policy experiments, we report the task
success rate under visual distribution shifts.

\subsection{Q1: Effectiveness of decoupled representation learning}
\label{decouple learning}
\newcommand{\best}[1]{\(\bm{#1}\)}

\begin{figure}[h]
    \centering
    \begin{subfigure}{0.19\linewidth}
        \centering
        \includegraphics[width=\linewidth]{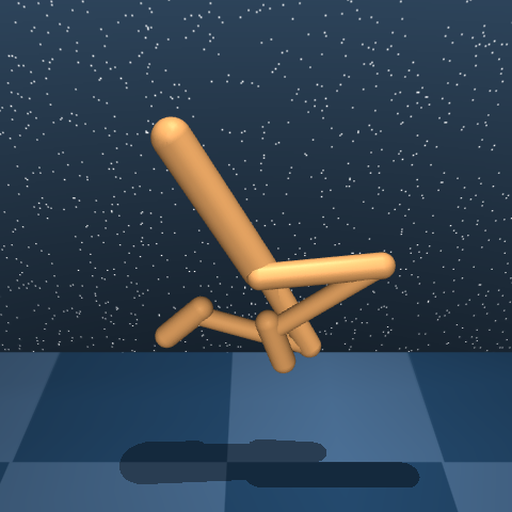}
        \caption{Training}
    \end{subfigure}
    \begin{subfigure}{0.19\linewidth}
        \centering
        \includegraphics[width=\linewidth]{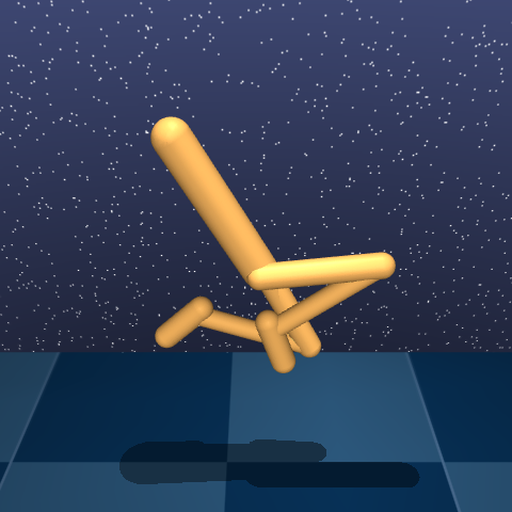}
        \caption{Color-easy}
    \end{subfigure}
    \begin{subfigure}{0.19\linewidth}
        \centering
        \includegraphics[width=\linewidth]{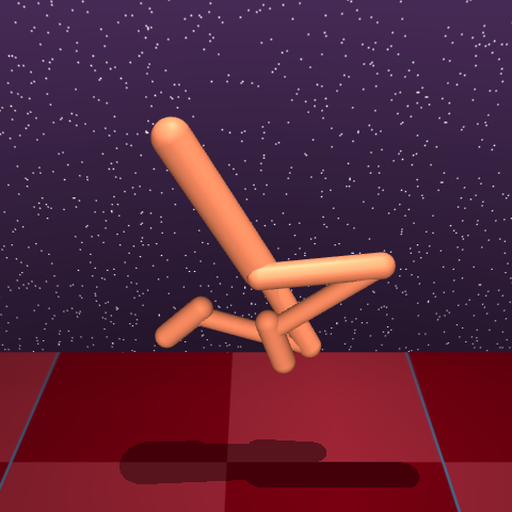}
        \caption{Color-hard}
    \end{subfigure}
    \begin{subfigure}{0.19\linewidth}
        \centering
        \includegraphics[width=\linewidth]{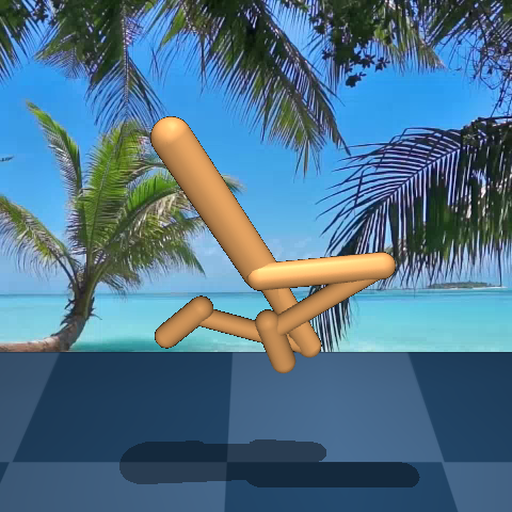}
        \caption{Video-easy}
    \end{subfigure}
    \begin{subfigure}{0.19\linewidth}
        \centering
        \includegraphics[width=\linewidth]{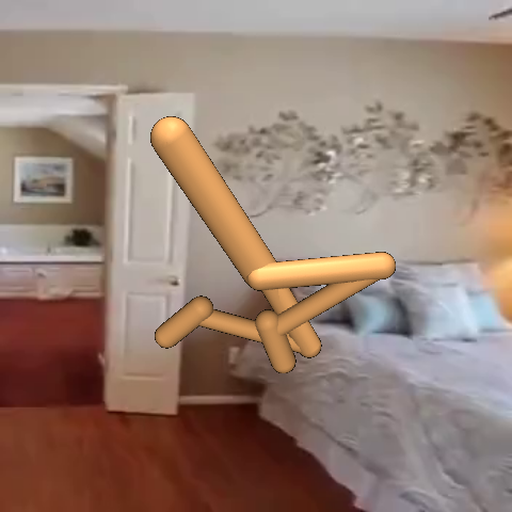}
        \caption{Video-hard}
    \end{subfigure}

    \caption{Examples of training and evaluation observations for Walker Walk in RL-ViGen DMC-GB. Color Easy and Color Hard change the scene appearance. Video Easy and Video Hard introduce video backgrounds; Video Hard also removes the floor and the walker's shadow.}
    \label{fig:dmc_variants}
\end{figure}

Overall, \textbf{STAR} not only achieves the best performance across all four DMC-GB tasks in the Original setting, but also shows strong zero-shot generalization under visual distribution shifts. Across the shifted settings, it achieves the best or competitive performance in most cases.  The gains are particularly clear in tasks where \textbf{STAR} learns a stronger
source-domain policy. For example, in \textit{Walker Walk} and
\textit{Cheetah Run}, \textbf{STAR} shows relatively large improvements in the Original
setting, and this advantage often carries over to shifted environments such as
Color Easy, Color Hard, and Video Easy. This suggests that learning a stronger
control-relevant reference representation in Stage 1 can provide a better target
for subsequent representation alignment.

While STAR does not uniformly outperform all baselines
under every visual shift, it achieves the highest mean
return in 13 of the 16 shifted settings.
In a few cases, such as \textit{Finger Spin} under Color Hard,
\textit{Cartpole SwingUp} under Video Easy, and
\textit{Cheetah Run} under Video Hard, it falls slightly
behind the best baseline.
\begin{table*}[h]
\centering
\small
\setlength{\tabcolsep}{2pt}
\renewcommand{\arraystretch}{0.95}

\caption{
Performance comparison on RL-ViGen DMC-GB.
We report mean episodic return $\pm$ standard deviation over four seeds.
The best result in each task--setting pair is shown in bold.
}
\label{tab:dmc_results}
\begin{tabular*}{\textwidth}{@{\extracolsep{\fill}}llcccccccc@{}}
\toprule
Setting & Task
& DrQ & SVEA & SGQN & SMG & SimGRL & SECANT
& \textbf{STAR} & $\Delta$ \\
\midrule

\multirow{4}{*}{Original}
& Walker
& $932{\pm}19$ & $851{\pm}78$ & $895{\pm}34$
& $877{\pm}93$ & $870{\pm}78$ & $904{\pm}21$
& $\mathbf{958{\pm}6}$ & $+26\,(3\%)$ \\

& Cheetah
& $524{\pm}127$ & $354{\pm}32$ & $284{\pm}21$
& $361{\pm}22$ & $310{\pm}38$ & $460{\pm}84$
& $\mathbf{615{\pm}52}$ & $+91\,(17\%)$ \\

& Finger
& $983{\pm}2$ & $968{\pm}24$ & $984{\pm}1$
& $979{\pm}3$ & $972{\pm}22$ & $956{\pm}21$
& $\mathbf{985{\pm}1}$ & $+1\,(1\%)$ \\

& Cartpole
& $868{\pm}12$ & $864{\pm}12$ & $861{\pm}7$
& $848{\pm}7$ & $861{\pm}12$ & $860{\pm}12$
& $\mathbf{872{\pm}11}$ & $+4\,(1\%)$ \\
\midrule

\multirow{4}{*}{Color Easy}
& Walker
& $772{\pm}145$ & $821{\pm}44$ & $856{\pm}62$
& $873{\pm}44$ & $799{\pm}101$ & $875{\pm}45$
& $\mathbf{939{\pm}15}$ & $+64\,(7\%)$ \\

& Cheetah
& $378{\pm}47$ & $313{\pm}46$ & $253{\pm}30$
& $358{\pm}11$ & $302{\pm}41$ & $423{\pm}75$
& $\mathbf{567{\pm}64}$ & $+144\,(34\%)$ \\

& Finger
& $950{\pm}34$ & $888{\pm}178$ & $921{\pm}29$
& $971{\pm}5$ & $972{\pm}8$ & $946{\pm}27$
& $\mathbf{975{\pm}10}$ & $+3\,(1\%)$ \\

& Cartpole
& $770{\pm}58$ & $828{\pm}48$ & $788{\pm}43$
& $843{\pm}11$ & $860{\pm}16$ & $858{\pm}13$
& $\mathbf{869{\pm}15}$ & $+9\,(1\%)$ \\
\midrule

\multirow{4}{*}{Color Hard}
& Walker
& $615{\pm}87$ & $781{\pm}35$ & $718{\pm}53$
& $806{\pm}49$ & $682{\pm}92$ & $800{\pm}48$
& $\mathbf{880{\pm}43}$ & $+74\,(9\%)$ \\

& Cheetah
& $251{\pm}38$ & $299{\pm}39$ & $229{\pm}18$
& $337{\pm}13$ & $305{\pm}31$ & $388{\pm}70$
& $\mathbf{493{\pm}91}$ & $+105\,(27\%)$ \\

& Finger
& $813{\pm}109$ & $879{\pm}183$ & $853{\pm}46$
& $912{\pm}15$ & $907{\pm}13$ & $\mathbf{939{\pm}15}$
& $907{\pm}41$ & $-32\,(3\%)$ \\

& Cartpole
& $551{\pm}129$ & $802{\pm}51$ & $743{\pm}33$
& $811{\pm}9$ & $812{\pm}27$ & $809{\pm}17$
& $\mathbf{824{\pm}34}$ & $+12\,(1\%)$ \\
\midrule

\multirow{4}{*}{Video Easy}
& Walker
& $709{\pm}76$ & $802{\pm}80$ & $860{\pm}35$
& $863{\pm}89$ & $847{\pm}81$ & $803{\pm}38$
& $\mathbf{950{\pm}8}$ & $+87\,(10\%)$ \\

& Cheetah
& $268{\pm}62$ & $277{\pm}25$ & $242{\pm}3$
& $333{\pm}33$ & $302{\pm}42$ & $264{\pm}76$
& $\mathbf{510{\pm}87}$ & $+177\,(53\%)$ \\

& Finger
& $538{\pm}59$ & $724{\pm}20$ & $946{\pm}22$
& $966{\pm}17$ & $947{\pm}24$ & $672{\pm}43$
& $\mathbf{980{\pm}7}$ & $+14\,(1\%)$ \\

& Cartpole
& $424{\pm}49$ & $811{\pm}17$ & $769{\pm}60$
& $787{\pm}18$ & $\mathbf{839{\pm}16}$ & $721{\pm}49$
& $837{\pm}40$ & $-2\,(1\%)$ \\
\midrule

\multirow{4}{*}{Video Hard}
& Walker
& $119{\pm}56$ & $417{\pm}96$ & $732{\pm}56$
& $802{\pm}103$ & $795{\pm}97$ & $331{\pm}34$
& $\mathbf{924{\pm}18}$ & $+122\,(15\%)$ \\

& Cheetah
& $60{\pm}6$ & $104{\pm}36$ & $189{\pm}21$
& $\mathbf{310{\pm}17}$ & $303{\pm}46$ & $77{\pm}26$
& $271{\pm}67$ & $-39\,(13\%)$ \\

& Finger
& $7{\pm}4$ & $242{\pm}40$ & $781{\pm}93$
& $925{\pm}39$ & $927{\pm}17$ & $174{\pm}28$
& $\mathbf{977{\pm}8}$ & $+50\,(5\%)$ \\

& Cartpole
& $133{\pm}30$ & $325{\pm}57$ & $644{\pm}46$
& $405{\pm}115$ & $746{\pm}69$ & $317{\pm}39$
& $\mathbf{828{\pm}21}$ & $+82\,(11\%)$ \\
\midrule

\multicolumn{2}{@{}l}{Original avg.}
& 826.8 & 759.3 & 756.0 & 766.3 & 753.3 & 795.0
& \textbf{857.5} & $+30.7\,(4\%)$ \\

\multicolumn{2}{@{}l}{Shifted avg.}
& 459.9 & 582.1 & 657.8 & 706.4 & 709.1 & 587.3
& \textbf{795.7} & $+86.6\,(12\%)$ \\

\bottomrule
\end{tabular*}

\end{table*}
\subsection{Q2: Performance on contact-rich manipulation}

\label{sec:experimental_setup}
We next evaluate whether \textbf{STAR} remains effective in contact-rich manipulation
tasks, where robust perception must be combined with precise object interaction.
We use two Robosuite tasks from RL-ViGen, \textit{Door} and \textit{TwoArmPegInHole}, under a 500K online interaction budget. Compared with DMC-GB, these tasks involve more structured scene geometry and contact-sensitive control, making them a challenging testbed for visual robustness.

Table~\ref{tab:robosuite_results} reports the results. The proposed method
achieves the best performance on both tasks in the Original setting, indicating that decoupled representation learning preserves strong source-domain control performance even in manipulation environments. Under visual distribution shifts, it also obtains the best performance in 7 out of 8 shifted settings. The gains are especially large on \textit{Door}, where our method consistently outperforms all baselines across Easy, Medium, Hard, and Video shifts.
\begin{figure}[t]
    \centering
    \begin{subfigure}{0.19\linewidth}
        \centering
        \includegraphics[width=\linewidth]{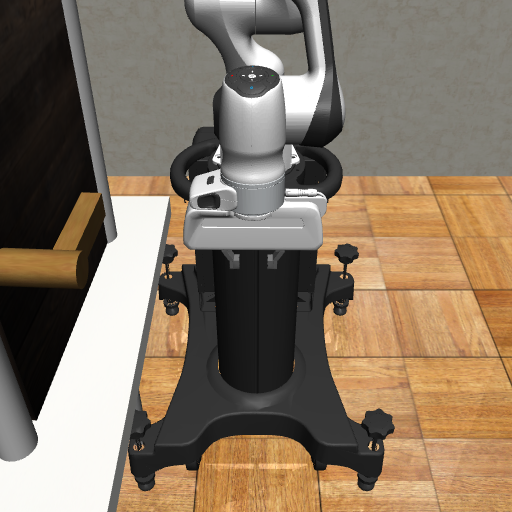}
        \caption{Training}
    \end{subfigure}
    \begin{subfigure}{0.19\linewidth}
        \centering
        \includegraphics[width=\linewidth]{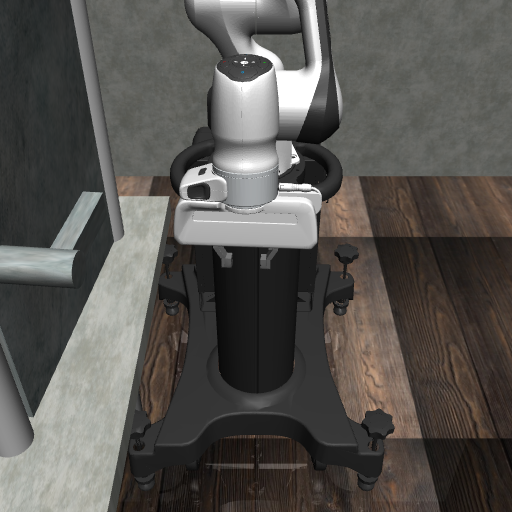}
        \caption{Easy}
    \end{subfigure}
    \begin{subfigure}{0.19\linewidth}
        \centering
        \includegraphics[width=\linewidth]{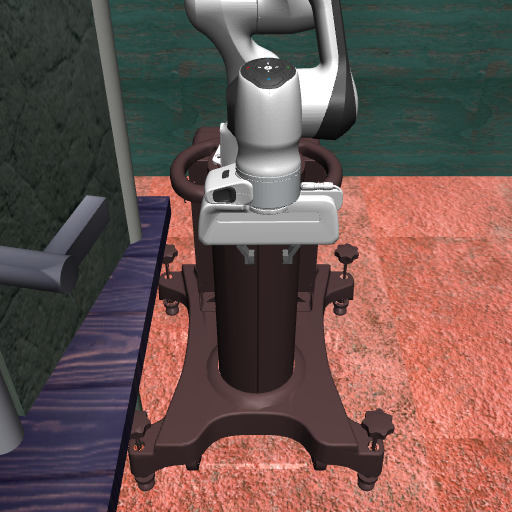}
        \caption{Medium}
    \end{subfigure}
    \begin{subfigure}{0.19\linewidth}
        \centering
        \includegraphics[width=\linewidth]{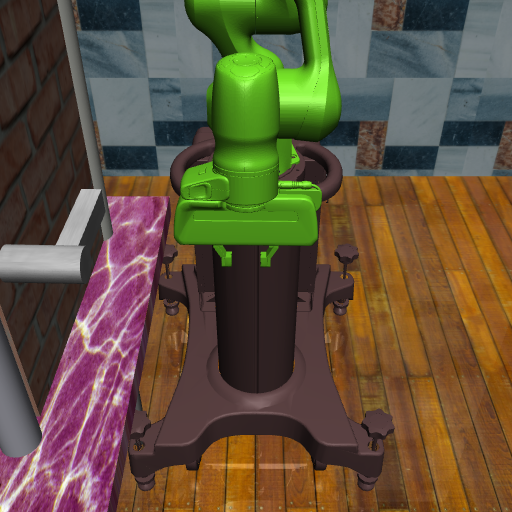}
        \caption{Hard}
    \end{subfigure}
    \begin{subfigure}{0.19\linewidth}
        \centering
        \includegraphics[width=\linewidth]{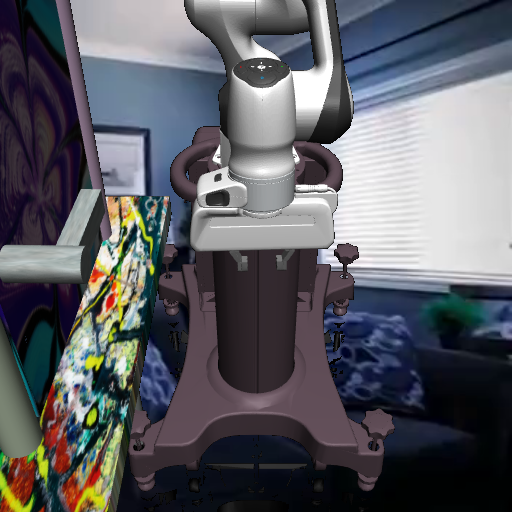}
        \caption{Video}
    \end{subfigure}
\caption{Examples of training and evaluation observations for RL-ViGen Robosuite tasks. The panels use the Original, Easy, Medium, Hard, and Video labels adopted in this paper; their mapping to the benchmark settings is described in the text.}
\label{fig:robosuite_variants}
\end{figure}

On \textit{TwoArmPegInHole}, the proposed method also shows strong robustness,
achieving the best performance in Easy, Medium, and Video settings. The only
exception is the Hard setting, where SECANT performs slightly better. Nevertheless, our method remains competitive in this case and substantially outperforms the other coupled robustness baselines.

Overall, these results show that the proposed framework is not limited to locomotion or simple continuous-control tasks. By preserving a strong control-relevant representation and aligning perturbed observations to it, our method provides robust zero-shot generalization in contact-rich manipulation environments.
\begin{table*}[h]
\centering
\small
\setlength{\tabcolsep}{2pt}
\renewcommand{\arraystretch}{1.0}
\caption{
Performance comparison on RL-ViGen Robosuite manipulation tasks.
We report mean episodic return $\pm$ standard deviation over four seeds.
The best result in each task--setting pair is shown in bold.
TwoArm denotes TwoArmPegInHole.
}
\label{tab:robosuite_results}
\begin{tabular*}{\textwidth}{@{\extracolsep{\fill}}llcccccccc@{}}
\toprule
Setting & Task
& DrQ & SVEA & SGQN & SMG & SimGRL & SECANT
& \textbf{STAR} & $\Delta$ \\
\midrule

\multirow{2}{*}{Original}
& TwoArm
& $399{\pm}84$ & $303{\pm}189$ & $282{\pm}43$
& $300{\pm}92$ & $334{\pm}127$ & $415{\pm}95$
& $\mathbf{473{\pm}6}$ & $+58\,(14\%)$ \\

& Door
& $232{\pm}221$ & $174{\pm}188$ & $279{\pm}151$
& $282{\pm}172$ & $199{\pm}250$ & $253{\pm}200$
& $\mathbf{455{\pm}32}$ & $+173\,(61\%)$ \\
\midrule

\multirow{2}{*}{Easy}
& TwoArm
& $259{\pm}45$ & $282{\pm}165$ & $281{\pm}40$
& $297{\pm}82$ & $317{\pm}110$ & $397{\pm}76$
& $\mathbf{461{\pm}13}$ & $+64\,(16\%)$ \\

& Door
& $48{\pm}33$ & $144{\pm}153$ & $180{\pm}86$
& $237{\pm}172$ & $165{\pm}209$ & $250{\pm}184$
& $\mathbf{440{\pm}34}$ & $+190\,(76\%)$ \\
\midrule

\multirow{2}{*}{Medium}
& TwoArm
& $163{\pm}26$ & $259{\pm}133$ & $273{\pm}27$
& $287{\pm}83$ & $296{\pm}77$ & $370{\pm}76$
& $\mathbf{397{\pm}22}$ & $+27\,(7\%)$ \\

& Door
& $12{\pm}8$ & $118{\pm}118$ & $146{\pm}80$
& $129{\pm}89$ & $86{\pm}103$ & $225{\pm}171$
& $\mathbf{442{\pm}38}$ & $+217\,(96\%)$ \\
\midrule

\multirow{2}{*}{Hard}
& TwoArm
& $149{\pm}10$ & $214{\pm}92$ & $251{\pm}14$
& $257{\pm}68$ & $201{\pm}42$ & $\mathbf{357{\pm}79}$
& $335{\pm}57$ & $-22\,(6\%)$ \\

& Door
& $10{\pm}16$ & $62{\pm}81$ & $119{\pm}93$
& $138{\pm}142$ & $46{\pm}69$ & $167{\pm}166$
& $\mathbf{202{\pm}145}$ & $+35\,(21\%)$ \\
\midrule

\multirow{2}{*}{Video}
& TwoArm
& $143{\pm}24$ & $152{\pm}20$ & $205{\pm}4$
& $168{\pm}13$ & $265{\pm}87$ & $243{\pm}25$
& $\mathbf{424{\pm}9}$ & $+159\,(60\%)$ \\

& Door
& $2{\pm}2$ & $40{\pm}39$ & $100{\pm}53$
& $51{\pm}23$ & $24{\pm}19$ & $47{\pm}28$
& $\mathbf{343{\pm}41}$ & $+243\,(243\%)$ \\
\midrule

\multicolumn{2}{@{}l}{Original avg.}
& 315.5 & 238.5 & 280.5 & 291.0 & 266.5 & 334.0
& \textbf{464.0} & $+130.0\,(39\%)$ \\

\multicolumn{2}{@{}l}{Shifted avg.}
& 98.3 & 158.9 & 194.4 & 195.5 & 175.0 & 257.0
& \textbf{380.5} & $+123.5\,(48\%)$ \\

\bottomrule
\end{tabular*}

\end{table*}
\subsection{Q3: Roles of Dynamics Supervision and Stage-2 Alignment}
\label{sec:component_ablation}

We conduct an ablation study to examine the roles of Stage-1 dynamics
supervision (FDM) and Stage-2 post-representation alignment (Stage 2).
Table~\ref{tab:ablation_summary} reveals a clear separation between their
contributions.
\begin{table}[h]
\caption{
Matched ablation of Stage-1 dynamics supervision (FDM) and Stage-2
post-representation alignment (Stage 2).
Values are average episodic returns; Shifted averages over all appearance-shift
conditions in each benchmark.
}
\label{tab:ablation_summary}
\centering
\small
\setlength{\tabcolsep}{5pt}
\renewcommand{\arraystretch}{1.05}

\begin{tabular*}{\linewidth}{@{\extracolsep{\fill}}llcccc@{}}
\toprule
&
&
\multicolumn{2}{c}{w/o Stage 2}
&
\multicolumn{2}{c}{w/ Stage 2}
\\
\cmidrule(lr){3-4}
\cmidrule(lr){5-6}
Benchmark
& Evaluation
& $-$FDM
& $+$FDM
& $-$FDM
& $+$FDM
\\
\midrule

\multirow{2}{*}{DMC}
& Original
& 852.5
& \textbf{858.0}
& 850.3
& 857.5
\\
& Shifted
& 399.9
& 399.3
& 773.4
& \textbf{795.7}
\\
\midrule

\multirow{2}{*}{Robosuite}
& Original
& 319.5
& \textbf{464.5}
& 315.5
& 464.0
\\
& Shifted
& 96.0
& 103.8
& 262.0
& \textbf{380.5}
\\
\bottomrule
\end{tabular*}

\end{table}
Stage 2 provides the primary gain in visual robustness.
Without dynamics supervision, adding Stage 2 increases the shifted average from
$399.9$ to $773.4$ on DMC and from $96.0$ to $262.0$ on Robosuite, while
leaving Original performance nearly unchanged.
This shows that post-representation alignment remains effective even when the
Stage-1 representation is learned without dynamics supervision.

Dynamics supervision plays a complementary role.
Without Stage 2, adding FDM has little effect on shifted performance
($399.9$ vs.\ $399.3$ on DMC and $96.0$ vs.\ $103.8$ on Robosuite), but
substantially improves Original performance on Robosuite from $319.5$ to
$464.5$.
When combined with Stage 2, FDM further increases the shifted average from
$773.4$ to $795.7$ on DMC and from $262.0$ to $380.5$ on Robosuite.

These results separate the two roles in STAR:
Stage 1 establishes a control-relevant reference, while Stage 2 provides
visual robustness by recovering this fixed reference from strongly augmented
observations.
Dynamics supervision improves the learned control reference, particularly on
Robosuite, whereas Stage 2 is the direct mechanism for post-hoc
robustification.
Full task-level results are provided in Appendix~\ref{app:full_ablation}.

\subsection{Q4: Policy-class extensibility}
\label{sec:Q3}

The fourth question asks whether the proposed framework can extend beyond
actor--critic-based visual RL policies to other policy classes. To this end, we
apply post-representation alignment to a pretrained Diffusion Policy~\citep{diffusion-policy}. This experiment tests whether robustness can be
improved by aligning visual representations alone, without retraining the
diffusion-based action generation module.

We evaluate this setting under visual distribution shifts constructed by
modifying scene appearance, such as textures, object appearance, and background
visuals, while keeping the underlying task unchanged. Details of these visual
modifications are provided in Appendix~\ref{diffusion_visual_shifts}.

Concretely, we initialize the robust visual encoder from the pretrained
Diffusion Policy encoder and apply the same offline representation alignment objective. 

After alignment, the robust encoder module is connected to the pretrained diffusion action module for evaluation. The results in Table~\ref{tab:diffusion_policy_results} show that post-representation alignment improves the robustness of Diffusion Policy under visual distribution shifts.

These findings support our broader claim that robustness learning can be separated from policy learning.
Since the action generation module is kept fixed, the improvement comes from aligning perturbed observations to the latent interface expected by the pretrained policy, suggesting that the proposed framework can serve as a general post-representation robustification mechanism for visuomotor policies.

\begin{table*}[h]
\centering
\caption{
Success rates (\%) of Diffusion Policy with and without
post-representation alignment (PRA).
Easy, Medium, and Hard denote increasing visual-shift severity.
}
\label{tab:diffusion_policy_results}
\setlength{\tabcolsep}{6pt}
\renewcommand{\arraystretch}{1.05}
\small
\begin{tabular*}{\textwidth}{@{\extracolsep{\fill}}llcccc@{}}
\toprule
Task
& Method
& Original
& Easy
& Medium
& Hard \\
\midrule

\multirow{2}{*}{Can}
& DP
& $\mathbf{100.0{\pm}0.0}$
& $39.3{\pm}4.1$
& $22.0{\pm}4.3$
& $14.0{\pm}3.3$ \\

& DP + PRA
& $99.3{\pm}0.9$
& $\mathbf{72.0{\pm}3.3}$
& $\mathbf{62.0{\pm}4.3}$
& $\mathbf{41.3{\pm}7.4}$ \\

\midrule

\multirow{2}{*}{Square}
& DP
& $96.0{\pm}1.6$
& $43.3{\pm}3.4$
& $28.0{\pm}1.6$
& $15.3{\pm}2.5$ \\

& DP + PRA
& $\mathbf{98.0{\pm}0.0}$
& $\mathbf{76.0{\pm}2.8}$
& $\mathbf{74.7{\pm}5.2}$
& $\mathbf{67.3{\pm}0.9}$ \\

\bottomrule
\end{tabular*}

\end{table*}
\section{Related work}
\label{sec:related_work}

\paragraph{Representation learning for visual RL.}
Visual RL must learn control from high-dimensional image observations while improving both sample efficiency and visual generalization. Prior work improves visual representations through auxiliary objectives, including contrastive learning methods~\citep{curl,crl}, dynamics-based prediction methods~\citep{spd,pbl,Ha2023DreamTG}, and broader self-supervised objectives such as reconstruction, future prediction, or latent world modeling~\citep{dreamer, mlr}. Another line focuses on robustness to visual shifts in background, color, texture, lighting, and object appearance through augmentation, consistency regularization, masking, saliency guidance, representation separation, or auxiliary losses~\citep{drq,svea,sgqn,smg,simgrl,pqda}. Despite their differences, these methods generally couple representation learning, robustness, and policy/value optimization within the same training loop.

SECANT~\citep{secant} is the closest prior work because it also separates policy learning and robustification into two stages. However, SECANT trains a student policy through DAgger-style~\citep{dagger}  online imitation under strong augmentation, whereas \textbf{STAR} freezes the Stage 1 control representation and performs purely offline post-representation alignment, without rollouts and actor--critic retraining.


\section{Discussion}
\label{discussion}

Our ablations show that STAR's two stages serve complementary roles: Stage-1 establishes a strong control-relevant representation, while Stage-2 recovers it under visual perturbations to provide the main robustness gain. This separation enables lightweight post-hoc robustification without additional environment interaction or downstream controller retraining, and applies to independently pretrained DrQ and Diffusion Policy. These results suggest a path toward broader pretrained visuomotor policies, including Vision-Language-Action models.

\paragraph{Limitations.}
Our framework has several limitations. First, Stage 2 depends on the quality of the control-relevant representation learned in Stage 1 and may inherit its shortcomings. Second, for imitation-based policies such as Diffusion Policy, improved robustness may slightly reduce original-environment performance. Finally, the random overlay augmentation used in our experiments does not cover all visual shifts. However, STAR can be extended to different types of visual perturbations by using appropriate augmentations in Stage 2, as demonstrated in Appendix Table~\ref{tab:geometry_comparison}.

 \paragraph{Future Work.}
Future work can improve both the formation and recovery of control-relevant representations. Stronger control-oriented objectives may provide better Stage-1 references, while control-aware alignment could selectively recover features or subspaces that matter most for downstream control rather than matching the entire latent uniformly. Extending this principle to broader visual shifts and larger pretrained visuomotor and Vision-Language-Action models is a promising direction.

\section*{Acknowledgements}

This work was supported in part by the National Research Foundation of Korea (NRF) (Grant No. RS-2024-00348376); the Institute of Information \& Communications Technology Planning \& Evaluation (IITP) (Grant Nos. RS-2024-00438686, RS-2022-II221045, RS-2025-02218768, and RS-2019-II190421); the National IT Industry Promotion Agency (NIPA) (Grant No. RS-2026-25621569); and the Industrial Technology Innovation Program (Grant No. RS-2025-25448266), with funding from the Korean government through the Ministry of Science and ICT (MSIT), the Ministry of Trade, Industry and Energy (MOTIE), and the Korea Evaluation Institute of Industrial Technology (KEIT).

\newpage

\bibliographystyle{unsrt}
\bibliography{ref}

\clearpage
\appendix
\raggedbottom

\section{Experimental Protocol and Implementation}
\label{sec:additional_details}
\label{app:experimental_details}
\label{app:rb_implementation}

This appendix separates implementation details from the evidence for the
two-stage design. We first describe the visual RL and Diffusion Policy
protocols. Appendix~\ref{app:rb_controls} then examines the contributions
of Stage-1 dynamics supervision and offline PRA, including its application
to pretrained DrQ. Appendix~\ref{sec:additional_ablations} studies alignment
capacity, Stage-2 objectives, and action consistency.
Appendix~\ref{app:rb_transfer} reports the geometric-shift extension.
Recorded computational cost is included with the visual RL protocol in
Appendix~\ref{app:training_time}.

\subsection{Visual RL training protocol}
\label{sec:implementation_details}
\label{train detail}

The visual RL experiments separate control learning from offline
representation alignment. Stage 1 trains the control reference for
$500\mathrm{K}$ environment steps using $84\times84$ RGB observations
with three stacked frames. Stage 2 performs $100\mathrm{K}$ offline
gradient updates using observations retained in the Stage-1 replay
buffer, without collecting additional environment interactions.
The reference encoder and downstream control modules remain fixed
during PRA; only the robust visual pathway is updated.

Table~\ref{tab:hyperparameters} summarizes the observation, optimization,
and budget settings. The distinction between environment steps and
gradient updates is important: the Stage-2 budget is additional
computation on existing data, not an extension of the interaction
budget. The visual RL experiments use an NVIDIA RTX 4090 GPU with
$24$\,GB of memory.

\begin{table}[H]
\caption{
Visual RL configuration. Stage 1 uses environment interaction;
Stage 2 uses only offline gradient updates on the retained replay buffer.
}
\label{tab:hyperparameters}

\centering
\begingroup
\small
\setlength{\tabcolsep}{5pt}
\renewcommand{\arraystretch}{1.08}

\begin{tabular}{@{}p{0.32\linewidth}p{0.62\linewidth}@{}}
\toprule
\textbf{Hyperparameter} & \textbf{Value} \\
\midrule
\multicolumn{2}{@{}l}{\emph{Observations and control}} \\
Observation size
& $84 \times 84$ \\

Frame stack
& $3$ \\

Discount factor $\gamma$
& $0.99$ \\

Batch size
& $256$ \\

Embedding size
& DMC-GB: $100$; Robosuite: $256$ \\

Action repeat
& Cartpole SwingUp: $8$; Walker Walk and Cheetah Run: $4$;
Finger Spin: $2$; Robosuite: $1$ \\

\midrule
\multicolumn{2}{@{}l}{\emph{Training budgets}} \\
Stage-1 interaction budget
& $500\mathrm{K}$ \\

Stage-2 update budget
& $100\mathrm{K}$  \\

Replay-buffer capacity
& $500\mathrm{K}$ \\

\midrule
\multicolumn{2}{@{}l}{\emph{Optimization}} \\
Actor optimizer
& Adam, $\beta_1=0.9$, $\beta_2=0.999$;
DMC-GB: $\mathrm{lr}=10^{-4}$;
Robosuite: $\mathrm{lr}=5\times10^{-5}$ \\

Critic optimizer
& Adam, $\beta_1=0.9$, $\beta_2=0.999$;
DMC-GB: $\mathrm{lr}=10^{-4}$;
Robosuite: $\mathrm{lr}=5\times10^{-5}$ \\

Dynamics loss weight $\lambda$
& DMC-GB: $5$; Robosuite: $1$ \\

Stage-2 alignment optimizer
& Adam, $\mathrm{lr}=10^{-4}$,
$\beta_1=0.9$, $\beta_2=0.999$ \\

\bottomrule
\end{tabular}

\endgroup
\end{table}

\subsection{Paired views and the alignment module}
\label{app:rb_paired_views}

For each retained observation, a single random spatial shift produces
the weak view. The reference branch processes this view, while the
robust branch processes the same view after an additional appearance
perturbation. The two branches therefore share their weak spatial
transform: the additional appearance perturbation, rather than an
independently sampled spatial shift, distinguishes the paired inputs.

The reference encoder remains fixed throughout Stage 2. Resampling a
weak view changes the input to this encoder but does not update the
reference mapping. In the default visual RL configuration, a four-layer
alignment module maps robust-encoder features to the latent interface
of the pretrained controller. The depth comparison in
Appendix~\ref{sec:alignment_depth} examines this architectural choice.

\subsection{Visual generalization settings}
\label{sec:visual_settings}
\label{visual setting}

Figures~\ref{fig:dmc_variants} and~\ref{fig:robosuite_variants} illustrate
the training and evaluation appearances in RL-ViGen~\citep{rl-vigen}.
Original denotes the training appearance. On DMC-GB, Color Easy and
Color Hard alter scene appearance, whereas Video Easy and Video Hard
introduce dynamic video backgrounds. Video Hard additionally removes
the floor and the agent's shadow. These settings distinguish changes
to scene appearance from changes that also introduce dynamic visual
content.

For Robosuite, Easy denotes a change in scene ID. The Medium, Hard,
and Video labels used in this paper correspond to the original
RL-ViGen Easy, Medium, and Hard settings, respectively. This is a
change in naming only; the underlying benchmark configurations are
unchanged. Unless otherwise stated, the visual RL tables report
Original separately, and their shifted averages exclude Original
and give equal weight to each reported task--shift pair.

\subsection{Training time}
\label{app:training_time}

Table~\ref{tab:wall_time_comparison} reports recorded approximate
training times on DMC using an NVIDIA RTX 4090 GPU. STAR comprises
$11.5$ hours for $500\mathrm{K}$ Stage-1 environment steps and $1.5$
hours for a $100\mathrm{K}$-update offline Stage-2 profiling run,
for a total of $13$ hours. The profiled Stage-2 update count matches
the visual RL budget in Table~\ref{tab:hyperparameters}.

The offline stage therefore adds approximately $13.0\%$ to the
recorded Stage-1 training time ($1.5/11.5$), without increasing the
environment-interaction budget. This separates the computational cost
of representation alignment from the cost of collecting more control
experience. The table provides configuration-specific timing context;
it is not a hardware-independent runtime guarantee and does not
measure the Diffusion Policy alignment schedule.

\begin{table}[H]
\caption{
Recorded approximate training time on DMC using an NVIDIA RTX 4090,
in hours. STAR comprises 11.5 hours for 500K Stage-1 environment steps
and 1.5 hours for a 100K-update offline Stage-2 profiling run.
}
\label{tab:wall_time_comparison}
\centering
\begingroup
\small
\setlength{\tabcolsep}{8pt}
\begin{tabular}{@{}lc@{}}
\toprule
Method & Training time (hours) \\
\midrule
DrQ & $8$ \\
SVEA & $11.5$ \\
SGQN & $14$ \\
SimGRL & $10$ \\
SMG & $18$ \\
STAR & $13$ ($11.5+1.5$)  \\
\bottomrule
\end{tabular}

\endgroup
\end{table}

\subsection{Diffusion Policy protocol}
\label{app:rb_diffusion_protocol}

We also apply PRA to pretrained Diffusion Policy~\citep{diffusion-policy}
to examine the same separation between visual adaptation and fixed
action generation in a demonstration-based policy. Offline alignment
uses the retained Robosuite Proficient-Human dataset, comprising
$200$ episodes in the reported configuration. Inputs contain third-person
and wrist views, with an independent three-layer MLP adapter of hidden
dimension $512$ for each view. This configuration is distinct from
the four-layer alignment module used in visual RL.

Only the robust encoders and adapters are updated. The diffusion
denoising and action-generation module remains fixed throughout the
$20$-epoch alignment schedule in Table~\ref{tab:rb_diffusion_hparams}.
Overlay images and mixing coefficients are resampled per observation
during offline training. At inference, the aligned visual features enter
the pretrained diffusion module at its visual-feature interface,
preserving the normalization placement of the pretrained pathway.
No new environment interaction is required for alignment.

\begin{table}[H]
\centering
\begingroup
\small
\setlength{\tabcolsep}{6pt}
\renewcommand{\arraystretch}{1.03}

\caption{
Diffusion Policy alignment configuration. The pretrained diffusion
module remains fixed throughout the 20-epoch offline schedule.
}
\label{tab:rb_diffusion_hparams}
\begin{tabular}{@{}p{0.35\linewidth}p{0.60\linewidth}@{}}
\toprule
Component & Configuration \\
\midrule
\multicolumn{2}{@{}l}{\emph{Data and visual interface}} \\
Dataset & Robosuite Proficient-Human \\
Demonstrations & $200$ episodes \\
Observation & $84\times84$ RGB images \\
Frame stack & $2$ \\
Views & Third-person and wrist \\
Adapters & Independent three-layer MLP per view \\
Adapter hidden dimension & $512$ \\
\midrule
\multicolumn{2}{@{}l}{\emph{Offline optimization}} \\
Alignment epochs & $20$ \\
Optimizer & AdamW \\
Learning rate & $10^{-4}$ \\
Weight decay & $10^{-6}$ \\
Batch size & $64$ \\
\midrule
\multicolumn{2}{@{}l}{\emph{Updated and frozen modules}} \\
Updated modules & Robust encoders and adapters \\
Frozen modules & Diffusion denoising and action module \\

\bottomrule
\end{tabular}
\par
\endgroup

\end{table}

\subsection{Diffusion Policy visual shifts}
\label{diffusion_visual_shifts}

\begin{figure}[H]
    \centering

    \begin{subfigure}{0.32\textwidth}
        \centering
        \includegraphics[width=\linewidth]{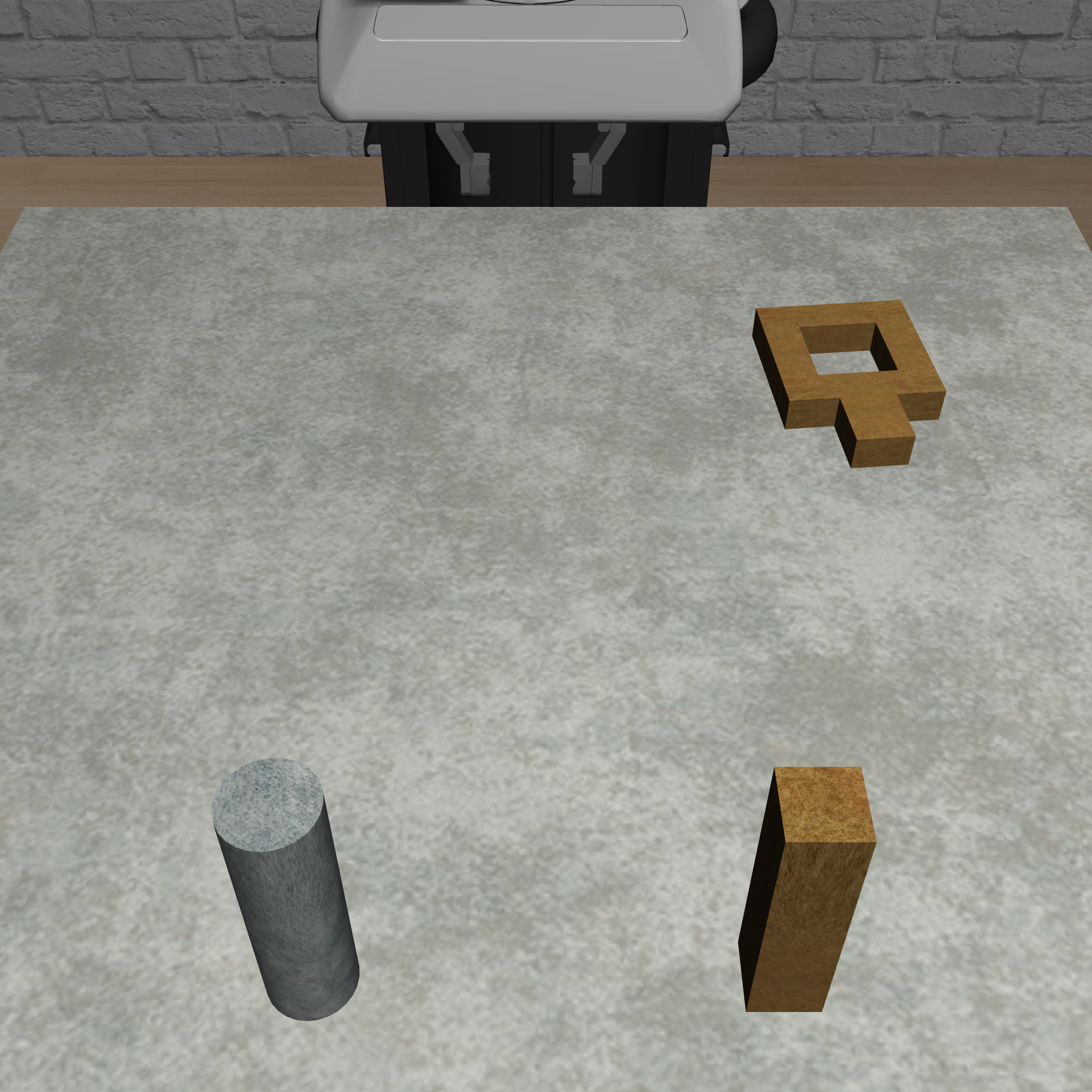}
        \caption{Square Easy}
        \label{fig:example_a}
    \end{subfigure}
    \hfill
    \begin{subfigure}{0.32\textwidth}
        \centering
        \includegraphics[width=\linewidth]{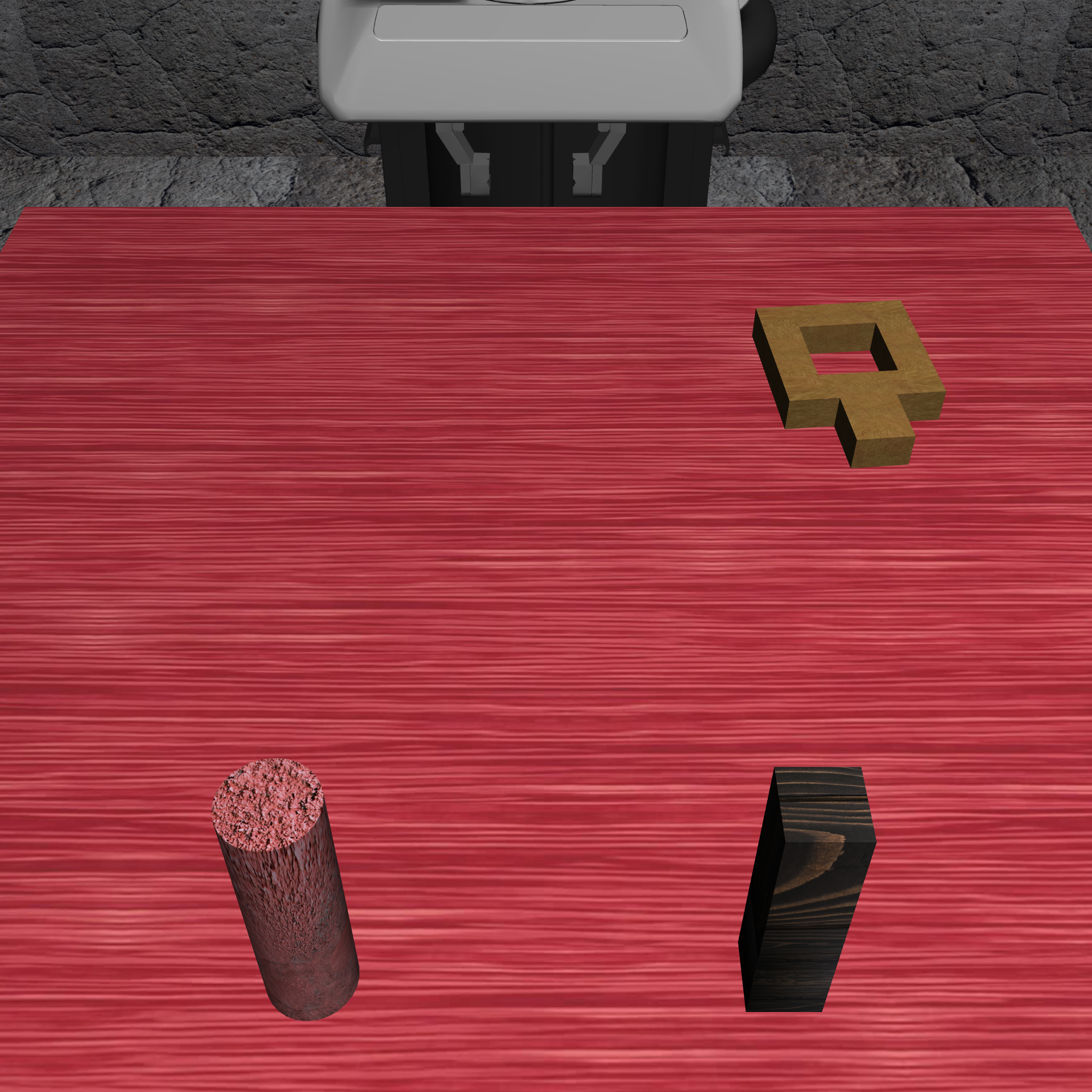}
        \caption{Square Medium}
        \label{fig:example_b}
    \end{subfigure}
    \hfill
    \begin{subfigure}{0.32\textwidth}
        \centering
        \includegraphics[width=\linewidth]{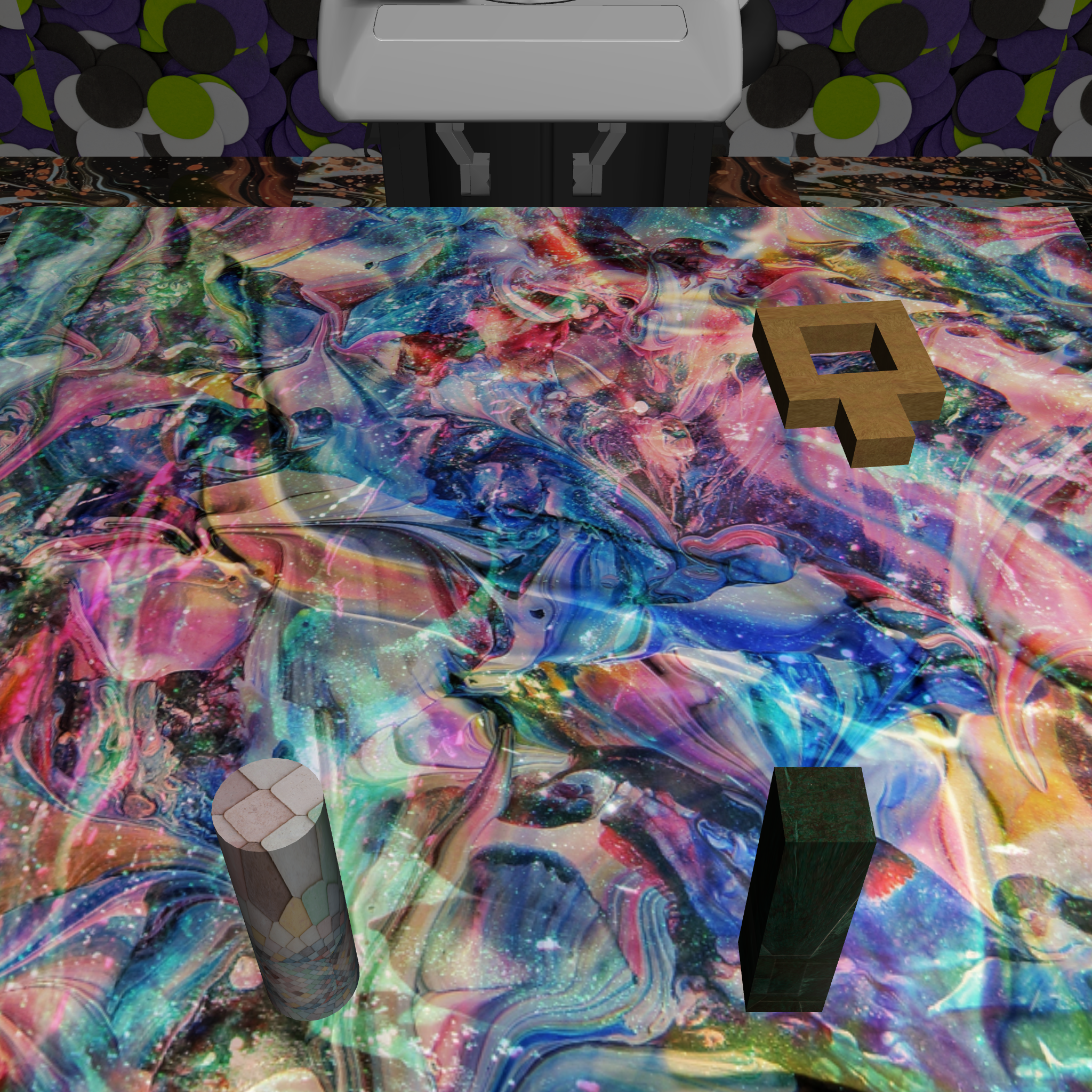}
        \caption{Square Hard}
        \label{fig:example_c}
    \end{subfigure}

    \caption{Square visual shifts for Diffusion Policy. Easy changes background appearance, Medium additionally modifies task-related visual elements, and Hard introduces stronger appearance changes.}
    \label{fig:square_examples}
\end{figure}

We evaluate Diffusion Policy on Can (PickPlaceCan) and Square
(NutAssemblySquare). Can requires grasping and placing a can, whereas
Square requires placing a nut onto a square peg. Original denotes the
training appearance. Easy changes background factors, such as table
and wall textures or colors; Medium additionally changes task-related
visual elements; and Hard introduces stronger appearance changes.
Figure~\ref{fig:square_examples} illustrates the Square settings.
These labels describe the Diffusion Policy evaluation protocol and
should be read separately from the Robosuite visual RL naming
convention above.

\subsection{Diagnostic Metrics for Figure~\ref{fig:motivation}}
\label{app:diagnostic_metrics}

We describe the computation and aggregation of representation drift
and normalized temporal-difference (TD) error in
Figure~\ref{fig:motivation}.

\paragraph{Fixed inputs and checkpoints.}
For each task, we sample 4,000 transitions from the corresponding
DrQ replay buffer to construct a fixed diagnostic probe.
The weak random-shift transformations applied to the current
and next observations are also held fixed.
All methods and checkpoints therefore use the same probe
transitions and transformed observations within each task.
We use ten checkpoints saved at 50K-step intervals,
from 50K to 500K environment steps.

\paragraph{Representation drift.}
Representation drift measures how differently a model represents
the same observation at different training stages.
Let $z_{k,i}$ denote the actual critic-input representation
of observation $i$ at checkpoint $k$.
The drift between consecutive checkpoints is
\begin{equation}
D_k
=
\operatorname{mean}_i
\left[
1-\cos\left(z_{k-1,i},z_{k,i}\right)
\right],
\label{eq:diagnostic_drift}
\end{equation}
where $\cos(\cdot,\cdot)$ denotes cosine similarity.
We compute the distance for each observation before averaging
over the probe.
For each trained run, we then average the nine interval values,
from 50K--100K through 450K--500K.
This measures changes within the same trained run;
latent vectors from different methods are not directly compared.

\paragraph{Normalized TD error.}
Normalized TD error measures the discrepancy between the current
critic prediction and its Bellman target, relative to the
target magnitude:
\begin{equation}
E_k
=
\frac{
\operatorname{mean}_i |q_{k,i}-y_{k,i}|
}{
\operatorname{mean}_i |y_{k,i}|+\epsilon
},
\qquad \epsilon=10^{-12}.
\label{eq:diagnostic_td}
\end{equation}
Here, $q_{k,i}$ is the minimum of the two current critics'
Q-values for the fixed observation and the action stored
in the transition.
The target $y_{k,i}$ is the SAC Bellman target computed using
the actor, target critics, and entropy coefficient associated
with checkpoint $k$.
The next action is sampled from that checkpoint's actor,
and the target uses the evaluated implementation's reward
scaling and bootstrap mask.

This metric divides the mean absolute residual by the mean
absolute target magnitude.
It is neither the mean of sample-wise ratios nor the critic's
training MSE loss.
For each trained run, we average the values over all ten
checkpoints.

\paragraph{Checkpoint comparison.}
Our aim is to compare how the same observation is represented
at different training stages, rather than to track every
intermediate change.
We use a 50K-step interval, matching the checkpoint spacing
available across the compared methods.
For example, the 100K--150K comparison measures the cosine
distance between the critic-input representations of the same
fixed observations at these two checkpoints.

This comparison measures how different the two representations
are, not how they changed between the checkpoints.
An intermediate change that is reversed before the next
checkpoint may therefore result in little measured drift.
We interpret the reported values as representation differences
at the chosen interval, without assuming that a longer interval
necessarily produces larger drift.
Normalized TD error is evaluated separately at each checkpoint
on the same grid and may miss transient spikes between checkpoints.

\section{Controlled Results}
\label{app:rb_controls}

The following experiments address two questions: how Stage-1 dynamics
supervision and Stage-2 PRA contribute within a matched architecture,
and whether PRA can also improve an independently pretrained RL agent.
The matched ablation separates the two stages, while the DrQ experiment
tests post-hoc application beyond the STAR training configuration.

\subsection{Matched dynamics and alignment ablations}
\label{app:full_ablation}

Tables~\ref{tab:rb_matched_dmc} and~\ref{tab:rb_matched_robosuite}
provide the task-level results underlying Table~\ref{tab:ablation_summary}.
The Stage-1 comparison varies forward-dynamics supervision (FDM) while
holding the STAR architecture, learning-rate configuration, optimizer,
interaction budget, and seed set fixed. For each Stage-1 checkpoint,
we evaluate both its original visual pathway and the pathway obtained
after offline PRA (Stage 2) using the retained replay buffer. Thus, the four
columns distinguish the effect of learning a reference with dynamics
supervision from the effect of subsequently aligning the visual pathway.

\begin{table}[H]
\centering
\begingroup
\small
\setlength{\tabcolsep}{4pt}
\renewcommand{\arraystretch}{1.05}
\caption{
Matched dynamics and PRA ablation on DMC-GB: mean episodic return
$\pm$ standard deviation over four seeds. FDM denotes Stage-1
forward-dynamics supervision; Stage 2 denotes offline PRA. Original averages
cover four tasks; shifted averages cover all 16 task--shift pairs.
Walker, Cheetah, Finger, and Cartpole abbreviate Walker Walk, Cheetah Run,
Finger Spin, and Cartpole SwingUp, respectively.
}
\label{tab:rb_matched_dmc}
\begin{tabular*}{\textwidth}{@{\extracolsep{\fill}}llcccc@{}}

\toprule
Setting
& Task
& $-\mathrm{FDM},-\mathrm{Stage 2}$
& $+\mathrm{FDM},-\mathrm{Stage 2}$
& $-\mathrm{FDM},+\mathrm{Stage 2}$
& $+\mathrm{FDM},+\mathrm{Stage 2}$ \\
\midrule

Original
& Walker
& $898{\pm}61$
& $950{\pm}13$
& $899{\pm}61$
& $958{\pm}6$ \\

& Cheetah
& $665{\pm}32$
& $624{\pm}36$
& $651{\pm}40$
& $615{\pm}52$ \\

& Finger
& $983{\pm}4$
& $986{\pm}1$
& $984{\pm}4$
& $985{\pm}1$ \\

& Cartpole
& $864{\pm}9$
& $872{\pm}10$
& $867{\pm}11$
& $872{\pm}11$ \\
\midrule

Video Easy
& Walker
& $521{\pm}86$
& $753{\pm}58$
& $886{\pm}67$
& $950{\pm}8$ \\

& Cheetah
& $261{\pm}25$
& $107{\pm}72$
& $492{\pm}25$
& $510{\pm}87$ \\

& Finger
& $631{\pm}25$
& $506{\pm}13$
& $967{\pm}18$
& $980{\pm}7$ \\

& Cartpole
& $370{\pm}55$
& $461{\pm}116$
& $817{\pm}37$
& $837{\pm}40$ \\
\midrule

Video Hard
& Walker
& $44{\pm}5$
& $29{\pm}6$
& $849{\pm}51$
& $924{\pm}18$ \\

& Cheetah
& $29{\pm}10$
& $17{\pm}11$
& $219{\pm}43$
& $271{\pm}67$ \\

& Finger
& $28{\pm}22$
& $17{\pm}17$
& $983{\pm}3$
& $977{\pm}8$ \\

& Cartpole
& $112{\pm}37$
& $85{\pm}19$
& $791{\pm}17$
& $828{\pm}21$ \\
\midrule

Color Easy
& Walker
& $608{\pm}23$
& $597{\pm}100$
& $857{\pm}56$
& $939{\pm}15$ \\

& Cheetah
& $315{\pm}86$
& $324{\pm}85$
& $565{\pm}60$
& $567{\pm}64$ \\

& Finger
& $953{\pm}34$
& $917{\pm}50$
& $968{\pm}26$
& $975{\pm}10$ \\

& Cartpole
& $600{\pm}63$
& $738{\pm}83$
& $856{\pm}5$
& $869{\pm}15$ \\
\midrule

Color Hard
& Walker
& $412{\pm}71$
& $300{\pm}46$
& $842{\pm}52$
& $880{\pm}43$ \\

& Cheetah
& $192{\pm}62$
& $215{\pm}50$
& $509{\pm}44$
& $493{\pm}91$ \\

& Finger
& $844{\pm}78$
& $827{\pm}50$
& $948{\pm}44$
& $907{\pm}41$ \\

& Cartpole
& $478{\pm}53$
& $496{\pm}101$
& $825{\pm}30$
& $824{\pm}34$ \\
\midrule

\multicolumn{2}{@{}l}{Original avg.}
& $852.5$
& $858.0$
& $850.3$
& $857.5$ \\

\multicolumn{2}{@{}l}{Shifted avg.}
& $399.9$
& $399.3$
& $773.4$
& $795.7$ \\

\bottomrule
\end{tabular*}
\par
\endgroup

\end{table}

\paragraph{DMC-GB: most of the shifted-return improvement follows PRA.}
In Table~\ref{tab:rb_matched_dmc}, adding dynamics supervision without
PRA changes the original average from $852.5$ to $858.0$, while the
shifted average remains nearly unchanged ($399.9$ versus $399.3$).
Applying PRA increases the shifted average to $773.4$ without dynamics
supervision and to $795.7$ with it. The corresponding original averages
change only slightly, from $852.5$ to $850.3$ and from $858.0$ to $857.5$.
The improvement is particularly visible under Video Hard: for Walker,
the dynamics-supervised reference scores $29\pm6$ before PRA and
$924\pm18$ after it. Dynamics supervision alone is therefore not
sufficient for robustness to the evaluated appearance shifts.

\begin{table}[H]
\centering
\begingroup
\caption{
Matched dynamics and PRA ablation on Robosuite: mean episodic return
$\pm$ standard deviation. FDM denotes Stage-1 forward-dynamics
supervision; Stage 2 denotes offline PRA. Original averages cover both tasks;
shifted averages cover all eight task--shift pairs.
}
\label{tab:rb_matched_robosuite}
\small
\setlength{\tabcolsep}{4pt}
\renewcommand{\arraystretch}{1.05}

\begin{tabular*}{\textwidth}{@{\extracolsep{\fill}}llcccc@{}}
\toprule
Setting
& Task
& $-\mathrm{FDM},-\mathrm{Stage 2}$
& $+\mathrm{FDM},-\mathrm{Stage 2}$
& $-\mathrm{FDM},+\mathrm{Stage 2}$
& $+\mathrm{FDM},+\mathrm{Stage 2}$ \\
\midrule

Original
& TwoArmPegInHole
& $349{\pm}175$
& $464{\pm}18$
& $344{\pm}177$
& $473{\pm}6$ \\

& Door
& $290{\pm}140$
& $465{\pm}19$
& $287{\pm}142$
& $455{\pm}32$ \\
\midrule

Easy
& TwoArmPegInHole
& $226{\pm}75$
& $267{\pm}18$
& $345{\pm}169$
& $461{\pm}13$ \\

& Door
& $77{\pm}35$
& $122{\pm}66$
& $276{\pm}152$
& $440{\pm}34$ \\
\midrule

Medium
& TwoArmPegInHole
& $149{\pm}27$
& $145{\pm}18$
& $325{\pm}154$
& $397{\pm}22$ \\

& Door
& $26{\pm}21$
& $21{\pm}18$
& $253{\pm}132$
& $442{\pm}38$ \\
\midrule

Hard
& TwoArmPegInHole
& $136{\pm}16$
& $136{\pm}11$
& $275{\pm}138$
& $335{\pm}57$ \\

& Door
& $6{\pm}4$
& $4{\pm}2$
& $89{\pm}111$
& $202{\pm}145$ \\
\midrule

Video
& TwoArmPegInHole
& $133{\pm}22$
& $134{\pm}19$
& $345{\pm}159$
& $424{\pm}9$ \\

& Door
& $15{\pm}14$
& $1{\pm}1$
& $188{\pm}188$
& $343{\pm}41$ \\
\midrule

\multicolumn{2}{@{}l}{Original avg.}
& $319.5$
& $464.5$
& $315.5$
& $464.0$ \\

\multicolumn{2}{@{}l}{Shifted avg.}
& $96.0$
& $103.8$
& $262.0$
& $380.5$ \\

\bottomrule
\end{tabular*}
\endgroup
\end{table}

\paragraph{Robosuite: reference quality and visual robustness play distinct roles.}
Table~\ref{tab:rb_matched_robosuite} shows a larger original-domain
benefit from dynamics supervision: the average increases from $319.5$
to $464.5$. Without PRA, however, the shifted average increases only
from $96.0$ to $103.8$. PRA raises these shifted averages to $262.0$
and $380.5$, respectively. With both components, the original average
is $464.0$, close to the $464.5$ reference value. The combined
configuration has the highest aggregate shifted mean, but it does not
eliminate every difficult case; for example, Door Hard remains at
$202\pm145$.

\paragraph{Interpretation.}
The aggregate results distinguish the two contributions rather than
treating them as interchangeable. Dynamics supervision improves the
control reference most clearly on Robosuite, whereas PRA improves
shifted performance for references trained both with and without that
supervision. Their combination has the highest shifted average on
both benchmarks, although it is not best in every individual DMC-GB
setting. These comparisons support the two-stage design without
implying that Stage-1 dynamics supervision is a prerequisite for PRA.

\subsection{Applying PRA to Pretrained DrQ}
\label{app:rb_drq}

The matched ablation above varies components within STAR.
Here, we ask whether offline PRA can improve an existing
DrQ agent pretrained without Stage-1 dynamics supervision.

\begin{wraptable}{r}{0.43\textwidth}
\vspace{-8pt}
\centering
\caption{Post-hoc PRA on pretrained DrQ.
Mean episodic returns.}
\label{tab:rb_drq_summary}
\vspace{3pt}

\begingroup
\normalsize
\renewcommand{\arraystretch}{1.1}

\begin{tabular*}{\linewidth}{
@{\extracolsep{\fill}}lrr@{}
}
\toprule
Setting & DrQ & DrQ+PRA \\
\midrule
DMC Orig.   & \textbf{826.8} & 821.5 \\
DMC Shift.  & 459.9 & \textbf{749.8} \\
\midrule
Robo Orig.  & \textbf{315.5} & 312.0 \\
Robo Shift. & 98.3 & \textbf{267.1} \\
\bottomrule
\end{tabular*}
\endgroup
\vspace{-8pt}
\end{wraptable}

The reference encoder and downstream controller remain
frozen, while only the robust encoder and alignment module
are updated. This evaluates a change to the visual pathway,
not additional optimization of the pretrained controller.

Table~\ref{tab:rb_drq_summary} reports the aggregate
returns. PRA increases the average shifted return from
$459.9$ to $749.8$ on DMC-GB and from $98.3$ to $267.1$
on Robosuite, corresponding to relative increases of
$63.0\%$ and $171.7\%$. Original-domain averages
decrease slightly, from $826.8$ to $821.5$ and from
$315.5$ to $312.0$, respectively. Thus, source
performance is approximately, rather than exactly,
preserved. These results support applying PRA to
the tested pretrained DrQ agents without retraining
their controllers or collecting new environment
interactions.

\section{Alignment Design and Diagnostics}
\label{sec:additional_ablations}

Having separated the contributions of the two stages, we next examine
how to configure the alignment stage. The depth ablation addresses
alignment-module capacity, the objective ablation tests additional
supervision beyond latent alignment, and the action-consistency
diagnostic measures output sensitivity to appearance at fixed states.
These analyses address different aspects of the method and are
reported separately below.

\subsection{Alignment-module depth}
\label{sec:alignment_depth}

We compare the configurations labeled w/o AM, 2-layer, 4-layer, and
8-layer in Tables~\ref{tab:align_layers_dmcgb}
and~\ref{tab:align_layers_robosuite}, where AM denotes the alignment
module. This architectural comparison should be distinguished from
removing Stage 2 in Appendix~\ref{app:full_ablation}: the label w/o AM
refers to the absence of the module, not to the $-\mathrm{Stage 2}$ column
of the matched ablation.

\begin{table}[H]
\centering
\begingroup
\small
\setlength{\tabcolsep}{4pt}
\renewcommand{\arraystretch}{1.05}

\caption{
Alignment-module depth on DMC-GB: mean episodic return $\pm$
standard deviation over four seeds. AM denotes the alignment module;
w/o AM denotes the configuration without this module. The four-layer
module is the visual RL default. Bold indicates the highest mean within
each task--setting pair, including ties, not statistical significance.
}
\label{tab:align_layers_dmcgb}
\begin{tabular*}{\textwidth}{@{\extracolsep{\fill}}llcccc@{}}
\toprule
Setting & Task
& w/o AM
& 2-layer
& 4-layer
& 8-layer \\
\midrule

\multirow{4}{*}{Original}
& Walker Walk
& $950{\pm}6$
& $949{\pm}11$
& $\mathbf{958{\pm}6}$
& $953{\pm}6$ \\

& Cheetah Run
& $600{\pm}40$
& $610{\pm}56$
& $\mathbf{615{\pm}52}$
& $579{\pm}87$ \\

& Finger Spin
& $983{\pm}1$
& $984{\pm}1$
& $\mathbf{985{\pm}1}$
& $\mathbf{985{\pm}0}$ \\

& Cartpole SwingUp
& $870{\pm}10$
& $\mathbf{872{\pm}9}$
& $\mathbf{872{\pm}11}$
& $869{\pm}8$ \\
\midrule

\multirow{4}{*}{Color Easy}
& Walker Walk
& $894{\pm}39$
& $938{\pm}11$
& $939{\pm}15$
& $\mathbf{945{\pm}14}$ \\

& Cheetah Run
& $517{\pm}88$
& $541{\pm}78$
& $\mathbf{567{\pm}64}$
& $496{\pm}103$ \\

& Finger Spin
& $968{\pm}11$
& $970{\pm}17$
& $\mathbf{975{\pm}10}$
& $970{\pm}11$ \\

& Cartpole SwingUp
& $868{\pm}10$
& $\mathbf{871{\pm}8}$
& $869{\pm}15$
& $869{\pm}8$ \\
\midrule

\multirow{4}{*}{Color Hard}
& Walker Walk
& $715{\pm}75$
& $846{\pm}77$
& $880{\pm}43$
& $\mathbf{904{\pm}33}$ \\

& Cheetah Run
& $455{\pm}85$
& $\mathbf{493{\pm}63}$
& $\mathbf{493{\pm}91}$
& $457{\pm}98$ \\

& Finger Spin
& $881{\pm}40$
& $897{\pm}41$
& $907{\pm}41$
& $\mathbf{910{\pm}30}$ \\

& Cartpole SwingUp
& $807{\pm}38$
& $819{\pm}26$
& $\mathbf{824{\pm}34}$
& $\mathbf{824{\pm}25}$ \\
\midrule

\multirow{4}{*}{Video Easy}
& Walker Walk
& $901{\pm}16$
& $946{\pm}8$
& $\mathbf{950{\pm}8}$
& $947{\pm}11$ \\

& Cheetah Run
& $441{\pm}66$
& $459{\pm}82$
& $\mathbf{510{\pm}87}$
& $457{\pm}129$ \\

& Finger Spin
& $946{\pm}12$
& $978{\pm}10$
& $\mathbf{980{\pm}7}$
& $979{\pm}6$ \\

& Cartpole SwingUp
& $780{\pm}28$
& $\mathbf{838{\pm}33}$
& $837{\pm}40$
& $835{\pm}26$ \\
\midrule

\multirow{4}{*}{Video Hard}
& Walker Walk
& $786{\pm}7$
& $885{\pm}50$
& $\mathbf{924{\pm}18}$
& $909{\pm}28$ \\

& Cheetah Run
& $259{\pm}48$
& $\mathbf{273{\pm}71}$
& $271{\pm}67$
& $255{\pm}70$ \\

& Finger Spin
& $917{\pm}23$
& $972{\pm}8$
& $\mathbf{977{\pm}8}$
& $973{\pm}9$ \\

& Cartpole SwingUp
& $732{\pm}63$
& $813{\pm}47$
& $\mathbf{828{\pm}21}$
& $800{\pm}53$ \\

\bottomrule
\end{tabular*}
\par
\endgroup

\end{table}

\paragraph{DMC-GB: four layers give the highest aggregate shifted mean.}
Averaging the reported means over the 16 shifted task--setting pairs
gives $741.7$, $783.7$, $795.7$, and $783.1$ for w/o AM, 2-layer,
4-layer, and 8-layer, respectively. These are unweighted averages
computed from Table~\ref{tab:align_layers_dmcgb}, not separate
measurements. The four-layer configuration improves over w/o AM most
clearly in settings such as Walker Video Hard ($924$ versus $786$).
Eight layers can help individual cases, including Walker Color Hard
($904$ versus $880$ with four layers), but do not improve the overall
shifted mean.

\begin{table}[H]
\centering

\caption{
Alignment-module depth on Robosuite: mean episodic return $\pm$
standard deviation over four seeds. AM denotes the alignment module;
w/o AM denotes the configuration without this module. The four-layer
module is the visual RL default. Bold indicates the highest mean within
each task--setting pair, including ties, not statistical significance.
}
\label{tab:align_layers_robosuite}
\begingroup
\small
\setlength{\tabcolsep}{4pt}
\renewcommand{\arraystretch}{1.05}

\begin{tabular*}{\textwidth}{@{\extracolsep{\fill}}llcccc@{}}
\toprule
Setting & Task
& w/o AM
& 2-layer
& 4-layer
& 8-layer \\
\midrule

\multirow{2}{*}{Original}
& TwoArmPegInHole
& $342{\pm}80$
& $467{\pm}15$
& $\mathbf{473{\pm}6}$
& $\mathbf{473{\pm}5}$ \\

& Door
& $453{\pm}29$
& $448{\pm}43$
& $\mathbf{455{\pm}32}$
& $452{\pm}37$ \\
\midrule

\multirow{2}{*}{Easy}
& TwoArmPegInHole
& $305{\pm}69$
& $441{\pm}17$
& $461{\pm}13$
& $\mathbf{463{\pm}10}$ \\

& Door
& $299{\pm}109$
& $428{\pm}43$
& $\mathbf{440{\pm}34}$
& $418{\pm}58$ \\
\midrule

\multirow{2}{*}{Medium}
& TwoArmPegInHole
& $235{\pm}48$
& $370{\pm}17$
& $397{\pm}22$
& $\mathbf{421{\pm}13}$ \\

& Door
& $254{\pm}143$
& $424{\pm}32$
& $\mathbf{442{\pm}38}$
& $383{\pm}73$ \\
\midrule

\multirow{2}{*}{Hard}
& TwoArmPegInHole
& $169{\pm}18$
& $291{\pm}78$
& $335{\pm}57$
& $\mathbf{353{\pm}48}$ \\

& Door
& $34{\pm}40$
& $184{\pm}130$
& $\mathbf{202{\pm}145}$
& $181{\pm}170$ \\
\midrule

\multirow{2}{*}{Video}
& TwoArmPegInHole
& $175{\pm}51$
& $395{\pm}35$
& $\mathbf{424{\pm}9}$
& $422{\pm}41$ \\

& Door
& $136{\pm}112$
& $309{\pm}67$
& $\mathbf{343{\pm}41}$
& $253{\pm}91$ \\

\bottomrule
\end{tabular*}
\par
\endgroup

\end{table}

\paragraph{Robosuite: additional depth has task-dependent effects.}
The analogous averages over the eight shifted pairs are $200.9$,
$355.3$, $380.5$, and $361.8$, computed from the reported means in
Table~\ref{tab:align_layers_robosuite}. Eight layers improve several
TwoArmPegInHole settings, but four layers obtain higher means on all
four shifted Door settings. For example, Door Video scores $343\pm41$
with four layers and $253\pm91$ with eight. Removing the module also
reduces original-domain TwoArmPegInHole performance ($342\pm80$
versus $473\pm6$), so its effect is not restricted to shifted inputs.

\paragraph{Default configuration.}
We use four layers for visual RL because this depth has the highest
aggregate shifted mean on both benchmarks and also performs well on
Original. The results do not support a monotonic improvement with
depth or uniform superiority in every setting. In particular, the
reported means and standard deviations do not establish that four
layers are statistically superior to every alternative. The
three-layer, per-view adapters used for Diffusion Policy remain a
separate configuration described in
Appendix~\ref{app:rb_diffusion_protocol}.

\subsection{Auxiliary objectives in Stage 2}
\label{sec:stage2_auxiliaries}

We next test whether adding task-related objectives improves upon
latent alignment alone. Tables~\ref{tab:stage2_objective_dmcgb}
and~\ref{tab:stage2_objective_robosuite} compare PRA with the addition
of forward-dynamics prediction (FW), Q-value consistency (Q), or
replay-buffer action reconstruction (Recon.). Every variant retains
latent alignment, the robust encoder, and the alignment module, while
the reference encoder and downstream controller remain fixed.

Two distinctions are important for interpreting this comparison.
First, FW is added during Stage 2; Stage-1 dynamics supervision is held
fixed across variants. Second, PRA+Recon. reconstructs the action
actually stored with each observation in the Stage-1 replay buffer,
not an action newly generated by querying the frozen policy. This
experiment therefore tests auxiliary losses added to PRA, rather than
replacing latent supervision with action reconstruction.

\begin{table}[H]
\centering
\caption{
Stage-2 auxiliary objectives on DMC-GB: mean episodic return $\pm$
standard deviation over four seeds. All variants retain PRA. FW, Q, and
Recon. add forward-dynamics prediction, Q-value consistency, and
replay-buffer action reconstruction, respectively. Stage-1 dynamics
supervision is held fixed. Shifted averages exclude Original.
Bold indicates the highest mean, including ties.
}
\label{tab:stage2_objective_dmcgb}
\begingroup
\small
\setlength{\tabcolsep}{4pt}
\renewcommand{\arraystretch}{1.05}

\begin{tabular*}{\textwidth}{@{\extracolsep{\fill}}llcccc@{}}
\toprule
Setting & Task
& PRA
& PRA+FW
& PRA+Q
& PRA+Recon. \\
\midrule

\multirow{4}{*}{Original}
& Walker
& $\mathbf{958{\pm}6}$
& $956{\pm}4$
& $398{\pm}339$
& $943{\pm}15$ \\

& Cheetah
& $615{\pm}52$
& $\mathbf{621{\pm}35}$
& $237{\pm}133$
& $497{\pm}283$ \\

& Finger
& $\mathbf{985{\pm}1}$
& $\mathbf{985{\pm}1}$
& $890{\pm}116$
& $900{\pm}52$ \\

& Cartpole
& $872{\pm}11$
& $870{\pm}11$
& $607{\pm}5$
& $\mathbf{873{\pm}10}$ \\
\midrule

\multirow{4}{*}{Color Easy}
& Walker
& $939{\pm}15$
& $\mathbf{953{\pm}7}$
& $300{\pm}257$
& $925{\pm}24$ \\

& Cheetah
& $\mathbf{567{\pm}64}$
& $546{\pm}86$
& $176{\pm}94$
& $405{\pm}240$ \\

& Finger
& $975{\pm}10$
& $\mathbf{977{\pm}4}$
& $868{\pm}137$
& $852{\pm}44$ \\

& Cartpole
& $869{\pm}15$
& $868{\pm}14$
& $581{\pm}1$
& $\mathbf{873{\pm}10}$ \\
\midrule

\multirow{4}{*}{Color Hard}
& Walker
& $\mathbf{880{\pm}43}$
& $867{\pm}58$
& $289{\pm}259$
& $813{\pm}50$ \\

& Cheetah
& $493{\pm}91$
& $\mathbf{497{\pm}61}$
& $138{\pm}76$
& $363{\pm}182$ \\

& Finger
& $907{\pm}41$
& $\mathbf{909{\pm}31}$
& $803{\pm}110$
& $784{\pm}18$ \\

& Cartpole
& $\mathbf{824{\pm}34}$
& $822{\pm}33$
& $507{\pm}19$
& $817{\pm}38$ \\
\midrule

\multirow{4}{*}{Video Easy}
& Walker
& $950{\pm}8$
& $\mathbf{952{\pm}3}$
& $344{\pm}300$
& $921{\pm}18$ \\

& Cheetah
& $\mathbf{510{\pm}87}$
& $482{\pm}140$
& $124{\pm}56$
& $347{\pm}186$ \\

& Finger
& $\mathbf{980{\pm}7}$
& $979{\pm}9$
& $867{\pm}113$
& $895{\pm}46$ \\

& Cartpole
& $837{\pm}40$
& $\mathbf{840{\pm}36}$
& $328{\pm}61$
& $\mathbf{840{\pm}29}$ \\
\midrule

\multirow{4}{*}{Video Hard}
& Walker
& $\mathbf{924{\pm}18}$
& $923{\pm}11$
& $274{\pm}209$
& $884{\pm}20$ \\

& Cheetah
& $271{\pm}67$
& $\mathbf{279{\pm}72}$
& $117{\pm}67$
& $173{\pm}111$ \\

& Finger
& $\mathbf{977{\pm}8}$
& $971{\pm}15$
& $853{\pm}101$
& $865{\pm}61$ \\

& Cartpole
& $828{\pm}21$
& $\mathbf{850{\pm}20}$
& $234{\pm}97$
& $820{\pm}65$ \\
\midrule

\multicolumn{2}{@{}l}{Original avg.}
& $857.5$
& $\mathbf{858.0}$
& $533.0$
& $803.3$ \\

\multicolumn{2}{@{}l}{Shifted avg.}
& $\mathbf{795.7}$
& $794.7$
& $425.2$
& $723.6$ \\

\bottomrule
\end{tabular*}
\par
\endgroup

\end{table}

\paragraph{DMC-GB: forward prediction changes little in the aggregate.}
PRA and PRA+FW have similar shifted averages ($795.7$ and $794.7$)
and original averages ($857.5$ and $858.0$). Individual settings favor
different variants, but the additional forward-prediction objective
does not improve the overall shifted mean. In contrast, PRA+Q and
PRA+Recon. reduce the shifted average to $425.2$ and $723.6$, and the
original average to $533.0$ and $803.3$. The degradation in these
configurations is therefore not confined to visual-shift evaluation.

\begin{table}[H]
\centering
\caption{
Stage-2 auxiliary objectives on Robosuite: mean episodic return $\pm$
standard deviation over four seeds. All variants retain PRA. FW, Q, and
Recon. add forward-dynamics prediction, Q-value consistency, and
replay-buffer action reconstruction, respectively. Stage-1 dynamics
supervision is held fixed. Shifted averages exclude Original.
TwoArm denotes TwoArmPegInHole. Bold indicates the highest mean.
}
\label{tab:stage2_objective_robosuite}
\begingroup
\small
\setlength{\tabcolsep}{4pt}
\renewcommand{\arraystretch}{1.05}

\begin{tabular*}{\textwidth}{@{\extracolsep{\fill}}llcccc@{}}
\toprule
Setting & Task
& PRA
& PRA+FW
& PRA+Q
& PRA+Recon. \\
\midrule

\multirow{2}{*}{Original}
& TwoArm
& $\mathbf{473{\pm}6}$
& $\mathbf{473{\pm}6}$
& $343{\pm}80$
& $457{\pm}25$ \\

& Door
& $\mathbf{455{\pm}32}$
& $447{\pm}43$
& $209{\pm}201$
& $391{\pm}125$ \\
\midrule

\multirow{2}{*}{Easy}
& TwoArm
& $461{\pm}13$
& $\mathbf{464{\pm}12}$
& $305{\pm}69$
& $436{\pm}28$ \\

& Door
& $\mathbf{440{\pm}34}$
& $424{\pm}62$
& $203{\pm}199$
& $337{\pm}98$ \\
\midrule

\multirow{2}{*}{Medium}
& TwoArm
& $397{\pm}22$
& $\mathbf{415{\pm}21}$
& $235{\pm}48$
& $400{\pm}34$ \\

& Door
& $\mathbf{442{\pm}38}$
& $412{\pm}42$
& $166{\pm}186$
& $274{\pm}106$ \\
\midrule

\multirow{2}{*}{Hard}
& TwoArm
& $335{\pm}57$
& $\mathbf{358{\pm}61}$
& $170{\pm}18$
& $345{\pm}25$ \\

& Door
& $202{\pm}145$
& $\mathbf{214{\pm}120}$
& $50{\pm}55$
& $91{\pm}52$ \\
\midrule

\multirow{2}{*}{Video}
& TwoArm
& $424{\pm}9$
& $\mathbf{435{\pm}11}$
& $176{\pm}50$
& $378{\pm}20$ \\

& Door
& $\mathbf{343{\pm}41}$
& $335{\pm}30$
& $107{\pm}124$
& $239{\pm}79$ \\
\midrule

\multicolumn{2}{@{}l}{Original avg.}
& $\mathbf{464.0}$
& $460.0$
& $276.0$
& $424.0$ \\

\multicolumn{2}{@{}l}{Shifted avg.}
& $380.5$
& $\mathbf{382.1}$
& $176.5$
& $312.5$ \\

\bottomrule
\end{tabular*}
\par
\endgroup

\end{table}

\paragraph{Robosuite: small aggregate gains from FW conceal task-level trade-offs.}
PRA+FW slightly increases the shifted average from $380.5$ to $382.1$,
while reducing the original average from $464.0$ to $460.0$.
For example, TwoArmPegInHole Hard improves from $335$ to $358$, whereas
Door Medium decreases from $442$ to $412$. PRA+Q and PRA+Recon.
again obtain lower shifted averages ($176.5$ and $312.5$) and lower
original averages ($276.0$ and $424.0$) than PRA alone.

\paragraph{Choice of Stage-2 objective.}
Across the two benchmarks, adding FW does not provide a consistent
aggregate improvement, while Q-consistency and replay-buffer action
reconstruction lower both original and shifted averages in the tested
configurations. We therefore use latent alignment alone as the default
Stage-2 objective. This conclusion is specific to the evaluated losses
and configurations; the tables do not identify the optimization
mechanism behind the degradation or rule out other auxiliary-loss
designs.

\subsection{Action consistency under visual shifts}
\label{sec:actor_prediction_stability}

Episodic returns measure closed-loop performance, but they do not
directly isolate how appearance changes affect the action at a fixed
state. Following the action-variance diagnostic~\citep{sada}, we
therefore measure action variation across Door Medium appearances
while holding the underlying state fixed. The reported variances
are $0.3002$ for SMG, $0.2496$ for SimGRL, and $0.1718$ for STAR.
STAR reduces this diagnostic by $0.0778$, or $31.2\%$, relative to
SimGRL.

This result indicates lower action sensitivity to the evaluated
appearance changes. It does not by itself establish action correctness
or long-horizon task success, and the comparison is between complete
methods rather than an isolated PRA ablation. We therefore use it as
a complementary diagnostic, with episodic returns providing the
closed-loop evaluation.

\section{Extension to a Geometric Shift Family}
\label{app:rb_transfer}

\subsection{Shift-aware geometric augmentation}
\label{app:rb_geometry}

The appearance-shift experiments use random overlay during Stage 2.
Here, we examine whether changing the augmentation can address a
specified geometric-shift family while keeping the learned control
reference fixed. We evaluate the Rotation Easy/Hard and Shift Easy/Hard
configurations ported from DMC-GB2~\citep{sada} to RL-ViGen~\citep{rl-vigen}.

Starting from the same Stage-1 control reference, STAR(G) replaces the
appearance overlay of STAR(O) with geometric augmentation matched to
the evaluation transformation families and ranges. The reference
encoder and downstream controller remain fixed. Augmentation design
uses knowledge of these families and ranges, but no observations or
interactions from the geometric test distributions. The experiment is
therefore shift-aware: it does not evaluate an augmentation selected
without knowledge of the target transformation family.

\begin{table}[H]
\caption{
Geometric-shift results: mean episodic return $\pm$ standard deviation.
O and G denote random-overlay and geometric augmentation, respectively.
SVEA (O) uses Original scores from Table~1 and geometric-shift scores
from our evaluation. SVEA$^{\dagger}$ (G) is an external reference from
SADA~\citep{sada}, with different training settings and five seeds;
our evaluations use four seeds. Averages are rounded to integers.
Bold indicates the highest reported mean; the external reference is not
a matched comparison.
}
\label{tab:geometry_comparison}
\centering
\begingroup
\small
\setlength{\tabcolsep}{4pt}
\renewcommand{\arraystretch}{1.05}

\begin{tabular*}{\textwidth}{@{\extracolsep{\fill}}llcccc@{}}
\toprule
Setting & Task
& DrQ
& SVEA (O)
& SVEA$^{\dagger}$ (G)
& STAR (G) \\
\midrule

\multirow{4}{*}{Original}
& Walker
& $932{\pm}19$
& $851{\pm}78$
& ---
& $\mathbf{945{\pm}18}$ \\

& Cheetah
& $524{\pm}127$
& $354{\pm}32$
& ---
& $\mathbf{594{\pm}39}$ \\

& Finger
& $\mathbf{983{\pm}2}$
& $968{\pm}24$
& ---
& $981{\pm}3$ \\

& Cartpole
& $\mathbf{868{\pm}12}$
& $864{\pm}12$
& ---
& $855{\pm}9$ \\
\midrule

\multirow{4}{*}{Rot. Easy}
& Walker
& $217{\pm}21$
& $212.5{\pm}19.6$
& $426{\pm}37$
& $\mathbf{942{\pm}16}$ \\

& Cheetah
& $91{\pm}10$
& $68.1{\pm}8.4$
& $147{\pm}31$
& $\mathbf{584{\pm}45}$ \\

& Finger
& $69{\pm}46$
& $102.7{\pm}7.3$
& $257{\pm}58$
& $\mathbf{964{\pm}33}$ \\

& Cartpole
& $253{\pm}13$
& $254.7{\pm}12.7$
& $422{\pm}23$
& $\mathbf{812{\pm}29}$ \\
\midrule

\multirow{4}{*}{Rot. Hard}
& Walker
& $132{\pm}11$
& $129.9{\pm}12.4$
& $228{\pm}25$
& $\mathbf{944{\pm}9}$ \\

& Cheetah
& $49{\pm}10$
& $41.7{\pm}2.4$
& $86{\pm}26$
& $\mathbf{591{\pm}46}$ \\

& Finger
& $36{\pm}24$
& $51.7{\pm}3.0$
& $128{\pm}25$
& $\mathbf{960{\pm}39}$ \\

& Cartpole
& $183{\pm}18$
& $186.3{\pm}4.9$
& $280{\pm}11$
& $\mathbf{808{\pm}57}$ \\
\midrule

\multirow{4}{*}{Shift Easy}
& Walker
& $108{\pm}10$
& $111.3{\pm}23.8$
& $692{\pm}67$
& $\mathbf{926{\pm}31}$ \\

& Cheetah
& $28{\pm}10$
& $31.4{\pm}7.8$
& $133{\pm}18$
& $\mathbf{579{\pm}37}$ \\

& Finger
& $23{\pm}34$
& $17.3{\pm}9.5$
& $460{\pm}85$
& $\mathbf{928{\pm}48}$ \\

& Cartpole
& $318{\pm}21$
& $359.5{\pm}42.1$
& $564{\pm}89$
& $\mathbf{725{\pm}35}$ \\
\midrule

\multirow{4}{*}{Shift Hard}
& Walker
& $52{\pm}6$
& $77.6{\pm}9.2$
& $154{\pm}46$
& $\mathbf{880{\pm}30}$ \\

& Cheetah
& $11{\pm}4$
& $23.9{\pm}10.1$
& $52{\pm}18$
& $\mathbf{500{\pm}34}$ \\

& Finger
& $1{\pm}0$
& $1.1{\pm}0.8$
& $90{\pm}48$
& $\mathbf{766{\pm}73}$ \\

& Cartpole
& $239{\pm}14$
& $256.1{\pm}21.0$
& $318{\pm}33$
& $\mathbf{554{\pm}40}$ \\
\midrule

\multicolumn{2}{@{}l}{Original avg.}
& $827$
& $759$
& ---
& $\mathbf{844}$ \\

\multicolumn{2}{@{}l}{Shifted avg.}
& $113$
& $120$
& $277$
& $\mathbf{779}$ \\

\bottomrule
\end{tabular*}
\par
\endgroup
\end{table}

\paragraph{Results and remaining limitations.}
Table~\ref{tab:geometry_comparison} reports a shifted average of $779$
for STAR(G), compared with $113$ for DrQ and $120$ for SVEA(O).
STAR(G) has the highest reported mean in each geometric task--shift
pair, while its original average is $844$. Robustness is nevertheless
incomplete under the stronger translations. For example, Shift Hard
reduces Cartpole from $855$ on Original to $554$, and Finger from
$981$ to $766$. These residual drops are important when interpreting
the aggregate improvement.

\paragraph{Scope of the comparison.}
SVEA$^{\dagger}$(G), with a shifted average of $277$, is an external
reference from the geometric-augmentation experiment in SADA. It uses
different training settings and five seeds, whereas our results use
four seeds, so it should not be read as a matched comparison. The
experiment supports using offline alignment with a specified geometric
augmentation family while retaining the controller; it does not
establish robustness to arbitrary unseen geometric transformations.

\section{Analysis of Coupled and Decoupled Representation Learning}
\label{app:moving_target}

\subsection{Why Coupled Representation Learning Is a Moving-Target Problem}
\label{app:coupled_analysis}

Let $o_t$ denote a clean or weakly augmented observation,
and let $\tilde{o}$ denote its strongly augmented view.
At online training iteration $k$, the visual encoder is
denoted by $E_{\theta_k}$ and the downstream control head,
such as a critic head, is denoted by $h_{\eta_k}$.
The control output is therefore computed as
$h_{\eta_k}(E_{\theta_k}(o))$.

In coupled robust visual reinforcement learning,
robustness-related objectives are optimized while the
encoder, critic, and actor are concurrently updated.
We examine this coupling from a representation-level
perspective. Let
\begin{equation}
    z_{\tilde{o}}^{\theta_k}
    = E_{\theta_k}(\tilde{o}),
    \label{eq:app_strong_latent}
\end{equation}
where $z_{\tilde{o}}^{\theta_k}$ is the strongly augmented
latent representation. The reference latent,
denoted by $z_{o,k}^{\mathrm{ref}}$, is produced either
by the online encoder $E_{\theta_k}(o_t)$ or by
a target/EMA encoder $E_{\bar{\theta}_k}(o_t)$,
depending on the specific coupled method.

Although existing coupled methods differ in their
objectives, many encourage the strongly perturbed
representation $z_{\tilde{o}}^{\theta_k}$ to align
with a clean or reference counterpart
$z_{o,k}^{\mathrm{ref}}$ through Q-consistency,
reconstruction, masking, or other auxiliary objectives.
Their common characteristic is that robustness-related
signals are defined using representations or predictions
produced by models that continue to evolve during
online RL.

This coupling can make optimization more difficult
for two reasons.

\paragraph{Propagation of representation mismatch.}
First, latent mismatch can propagate through the
downstream control head. If $h_{\eta_k}$ is locally
$K_h$-Lipschitz, then
\begin{equation}
\begin{aligned}
&\left\|
h_{\eta_k}(z_{\tilde{o}}^{\theta_k})
-
h_{\eta_k}(z_{o,k}^{\mathrm{ref}})
\right\|_2 \\
&\qquad\leq
K_h
\left\|
z_{\tilde{o}}^{\theta_k}
-
z_{o,k}^{\mathrm{ref}}
\right\|_2.
\end{aligned}
\label{eq:app_lipschitz}
\end{equation}
Thus, a mismatch in representation space can induce
a mismatch in downstream control predictions.
This effect may be more pronounced when the control
head is sensitive to its latent input.

\paragraph{Deviation of the reference representation.}
Second, and more importantly, the reference itself
can move during online training. For a fixed observation $o$, let $z_o^{\mathrm{ref}}$
denote the reference representation obtained at the
end of online control learning.

Even if the strongly augmented representation is
close to the current reference, its distance to
the stable control representation satisfies
\begin{equation}
\begin{aligned}
\left\|
z_{\tilde{o}}^{\theta_k} - z_o^{ref}
\right\|_2
&\leq
\underbrace{
\left\|
z_{\tilde{o}}^{\theta_k}
-
z_{o,k}^{\mathrm{ref}}
\right\|_2
}_{\delta_k^1} \\
&\quad+
\underbrace{
\left\|
z_{o,k}^{\mathrm{ref}}
-
z_o^{ref}
\right\|_2
}_{\delta_k^2}.
\end{aligned}
\label{eq:app_moving_target}
\end{equation}

Here, $\delta_k^1$ represents the current
strong-to-reference alignment error, while
$\delta_k^2$ measures the deviation of the current
reference from the stable control-oriented
representation.

From the perspective of the eventual stable
control reference, coupled robustification must
therefore contend with not only the current
alignment error $\delta_k^1$, but also the
reference-deviation term $\delta_k^2$.

This does not imply that strong augmentation or
coupled methods are inherently ineffective.
Rather, it suggests that online robustification
can be challenging when robustness-related
objectives are optimized before the control
representation has stabilized. This observation
motivates separating robustness learning from
online control learning using a fixed
control-oriented reference.

\subsection{Decoupled Representation Alignment}

To address the moving-target issue, STAR separates control
representation learning from robustness learning.

In Stage 1, the visual encoder, critic, and actor are trained
through online RL in the source environment.
After Stage 1, the control encoder is frozen and serves as
a fixed reference.

Let $E_C$ denote the frozen control encoder, $E_R$ the robust
encoder, and $g_\phi$ the alignment module.
Given a clean or weakly augmented observation $o$ and its
strongly augmented counterpart $\tilde{o}$, we define
\begin{equation}
    z_o^{\mathrm{ref}} = E_C(o),
    \qquad
    z_{\tilde{o}}^R = g_\phi(E_R(\tilde{o})).
\end{equation}

Here, $z_o^{\mathrm{ref}}$ denotes the control-relevant
reference representation learned in Stage 1.
Since the actor and critic are trained on this representation,
Stage 2 aims to recover the same latent representation from
strongly augmented observations, preserving compatibility
with the frozen downstream controller.

Specifically, Stage 2 minimizes the representation alignment
objective
\begin{equation}
    \mathcal{L}_{\mathrm{align}}
    =
    \mathbb{E}_{(o,\tilde{o})}
    \left[
        \left\|
        z_{\tilde{o}}^R -
        \mathrm{sg}\!\left[z_o^{\mathrm{ref}}\right]
        \right\|_2^2
    \right],
\end{equation}
where $\mathrm{sg}[\cdot]$ denotes the stop-gradient operation.

Since $E_C$ remains frozen throughout Stage 2, the reference
mapping is fixed during robustness learning.
Consequently, only the robust encoder $E_R$ and the alignment
module $g_\phi$ are updated, while the reference encoder,
critic, and actor remain unchanged.

\paragraph{Comparison with coupled robustification.}
The structural distinction between the two formulations
can be understood through their representation errors.

In coupled robustification, the distance to the eventual
stable control representation is bounded by both the current
alignment error and the deviation of the evolving reference,
as shown in Eq.~(13).

By contrast, decoupled robustification directly aligns the
strong-view representation with the fixed control reference.
If Stage 2 achieves an alignment tolerance $\delta$ for an
observation pair, then
\begin{equation}
    \left\|
    z_{\tilde{o}}^R - z_o^{\mathrm{ref}}
    \right\|_2
    \leq \delta.
\end{equation}

The structural difference can therefore be summarized as
\begin{equation}
\begin{aligned}
    \text{Coupled:}   &\quad \delta_k^1 + \delta_k^2, \\
    \text{Decoupled:} &\quad \delta.
\end{aligned}
\end{equation}

This comparison does not provide a performance guarantee
or assume that $\delta$ is always smaller than
$\delta_k^1 + \delta_k^2$.
It highlights the role of decoupling.
By freezing the control encoder before robustness learning,
STAR removes the reference-deviation term $\delta_k^2$
from the alignment formulation and transforms robustification
into a fixed-target representation recovery problem.
\clearpage
\section*{NeurIPS Paper Checklist}
\begin{enumerate}

\item {\bf Claims}
    \item[] Question: Do the main claims made in the abstract and introduction accurately reflect the paper's contributions and scope?
    \item[] Answer: \answerYes{} 
    \item[] Justification: The abstract and introduction clearly include the claims made in the paper.

\item {\bf Limitations}
    \item[] Question: Does the paper discuss the limitations of the work performed by the authors?
    \item[] Answer: \answerYes{} 
    \item[] Justification: The limitations and future work are discussed in the Section ~\ref{discussion}. 

\item {\bf Theory assumptions and proofs}
    \item[] Question: For each theoretical result, does the paper provide the full set of assumptions and a complete (and correct) proof?
    \item[] Answer: \answerNo{} 
    \item[] Justification: 

    \item {\bf Experimental result reproducibility}
    \item[] Question: Does the paper fully disclose all the information needed to reproduce the main experimental results of the paper to the extent that it affects the main claims and/or conclusions of the paper (regardless of whether the code and data are provided or not)?
    \item[] Answer: \answerYes{} 
    \item[] Justification:  The paper reports the experimental setup, evaluation protocol, and implementation details needed to reproduce the main results.

\item {\bf Open access to data and code}
    \item[] Question: Does the paper provide open access to the data and code, with sufficient instructions to faithfully reproduce the main experimental results, as described in supplemental material?
    \item[] Answer: \answerYes{} 
    \item[] Justification: The paper includes experiments requiring code. 

\item {\bf Experimental setting/details}
    \item[] Question: Does the paper specify all the training and test details (e.g., data splits, hyperparameters, how they were chosen, type of optimizer) necessary to understand the results?
    \item[] Answer: \answerYes{}{} 
    \item[] Justification:  The experimental setting is presented in the paper in Appendix ~\ref{train detail}

\item {\bf Experiment statistical significance}
    \item[] Question: Does the paper report error bars suitably and correctly defined or other appropriate information about the statistical significance of the experiments?
    \item[] Answer: \answerYes{} 
    \item[] Justification: The paper reports the mean and standard deviation of the results in the tables

\item {\bf Experiments compute resources}
    \item[] Question: For each experiment, does the paper provide sufficient information on the computer resources (type of compute workers, memory, time of execution) needed to reproduce the experiments?
    \item[] Answer: \answerYes{} 
    \item[] Justification: The paper includes experiments compute resources.
    
\item {\bf Code of ethics}
    \item[] Question: Does the research conducted in the paper conform, in every respect, with the NeurIPS Code of Ethics \url{https://neurips.cc/public/EthicsGuidelines}?
    \item[] Answer: \answerYes{} 
    \item[] Justification: The research was conducted in accordance with the NeurIPS Code of Ethics.

\item {\bf Broader impacts}
    \item[] Question: Does the paper discuss both potential positive societal impacts and negative societal impacts of the work performed?
    \item[] Answer: \answerNA{} 
    \item[] Justification: There is no societal impact of the work performed.
    
\item {\bf Safeguards}
    \item[] Question: Does the paper describe safeguards that have been put in place for responsible release of data or models that have a high risk for misuse (e.g., pre-trained language models, image generators, or scraped datasets)?
    \item[] Answer: \answerNA{} 
    \item[] Justification: The paper does not involve data or models with high misuse risk

\item {\bf Licenses for existing assets}
    \item[] Question: Are the creators or original owners of assets (e.g., code, data, models), used in the paper, properly credited and are the license and terms of use explicitly mentioned and properly respected?
    \item[] Answer: \answerYes{} 
    \item[] Justification:  Creators or original owners of assets used in the paper, are properly credited.

\item {\bf New assets}
    \item[] Question: Are new assets introduced in the paper well documented and is the documentation provided alongside the assets?
    \item[] Answer: \answerNA{} 
    \item[] Justification: The paper does not release new assets.

\item {\bf Crowdsourcing and research with human subjects}
    \item[] Question: For crowdsourcing experiments and research with human subjects, does the paper include the full text of instructions given to participants and screenshots, if applicable, as well as details about compensation (if any)? 
    \item[] Answer: \answerNA{} 
    \item[] Justification: The paper does not involve crowdsourcing nor research with human subjects

\item {\bf Institutional review board (IRB) approvals or equivalent for research with human subjects}
    \item[] Question: Does the paper describe potential risks incurred by study participants, whether such risks were disclosed to the subjects, and whether Institutional Review Board (IRB) approvals (or an equivalent approval/review based on the requirements of your country or institution) were obtained?
    \item[] Answer: \answerNA{} 
    \item[] Justification: The paper does not involve crowdsourcing nor research with human subjects.

\item {\bf Declaration of LLM usage}
    \item[] Question: Does the paper describe the usage of LLMs if it is an important, original, or non-standard component of the core methods in this research? Note that if the LLM is used only for writing, editing, or formatting purposes and does \emph{not} impact the core methodology, scientific rigor, or originality of the research, declaration is not required.
    \item[] Answer: \answerNA{} 
    \item[] Justification: LLMs were not used as part of the core methodology, experiments, or analysis in this research.

\end{enumerate}
\end{document}